\documentclass[letterpaper]{article} % DO NOT CHANGE THIS
\usepackage{aaai2027}  % DO NOT CHANGE THIS
\usepackage[hyphens]{url}  % DO NOT CHANGE THIS
\usepackage{graphicx} % DO NOT CHANGE THIS
\usepackage{natbib}  % DO NOT CHANGE THIS AND DO NOT ADD ANY OPTIONS TO IT
\usepackage{caption} % DO NOT CHANGE THIS AND DO NOT ADD ANY OPTIONS TO IT
\usepackage{algorithm}
\usepackage{newfloat}
\usepackage{listings}
\DeclareCaptionStyle{ruled}{labelfont=normalfont,labelsep=colon,strut=off} % DO NOT CHANGE THIS
\floatstyle{ruled}
\newfloat{listing}{tb}{lst}{}
\floatname{listing}{Listing}

\usepackage{booktabs}

\usepackage{soul}

\usepackage{amsmath}
\usepackage{amsthm}
\usepackage{amssymb}

\DeclareMathOperator{\supp}{supp}
\usepackage{multirow}
\usepackage{graphicx}
\usepackage[table]{xcolor}

\newtheorem{theorem}{Theorem} 
 
\newtheorem{proposition}{Proposition} 
\newtheorem{corollary}{Corollary} 

\theoremstyle{definition}
 
\newtheorem{assumption}{Assumption}

\theoremstyle{remark}

\usepackage{algpseudocode}

\usepackage{enumitem}
\usepackage{cancel}
\usepackage{bm}

\def\u{\mathbf{u}}
\def\x{\mathbf{x}}
\def\t{\mathbf{t}}

\def\T{\mathbf{T}}
\def\X{\mathbf{X}}
\def\bR{{\mathbb R}}

\def\bE{{\mathbb E}}
\def\E{{\mathbb E}}

\def\bz{{\mathbf z}}

\title{Heterogeneous Dose-Response Surface Estimation via Blockwise Decomposition under Limited Overlap}
\author{
    Weilin Chen\textsuperscript{\rm 1},
    Ruichu Cai\textsuperscript{\rm 2,3}\corresponding, 
    Peilin Zhan\textsuperscript{\rm 2}, 
    Yuguang Yan\textsuperscript{\rm 2}, 
    Jixing Xu\textsuperscript{\rm 4}, 
    Fei Wang\textsuperscript{\rm 4}, 
    Zeqin Yang\textsuperscript{\rm 4}, 
    Haoxuan Li\textsuperscript{\rm 5}, 
    Zhouchen Lin\textsuperscript{\rm 1}\corresponding
}
\affiliations{
    \textsuperscript{\rm 1}State Key Lab of General Artificial Intelligence, School of Intelligence Science and Technology, Peking University\\
    \textsuperscript{\rm 2}School of Computer Science, Guangdong University of Technology\\
    \textsuperscript{\rm 3}Guangdong Provincial Key Laboratory of Media Convergence and Digital Creativity\\
    \textsuperscript{\rm 4}Didi Chuxing\\
    \textsuperscript{\rm 5}Institute for Artificial Intelligence, Peking University
    \\
    chenweilin.chn@gmail.com, 
    cairuichu@gmail.com, 
    zhanpeilin1@mails.gdut.edu.cn,
    ygyan@gdut.edu.cn,\\
    \{stevenxujixing, unsungwangfei, yangzeqin\}@didiglobal.com,
    \{hxli, zlin\}@pku.edu.cn
}

\begin{document}

\maketitle

\begin{abstract}
Estimating heterogeneous treatment effects under multiple continuous treatments is challenging but important across domains.
Under multiple continuous treatments, the target estimand is the heterogeneous dose-response surface (HDRS), a high-dimensional causal surface over the joint treatment space.
Existing methods mainly aim at improving estimation accuracy 
while still relying on sufficient overlap over the full treatment space.
However, under limited overlap, learning the HDRS is difficult 
not only because estimating a high-dimensional surface is statistically challenging, 
but also because the corresponding parts of the surface are not identifiable from observational data.
To address this, we propose a structured solution based on blockwise projected causal surfaces defined on low-dimensional treatment subsets.
These projected surfaces induce an exact decomposition of the global HDRS.
By imposing a structural prior on the active treatment blocks, we reduce the original full-dimensional problem to a collection of lower-dimensional causal tasks that require overlap only at the block level.
The reconstruction is exact under block sparsity and incurs an explicit structural approximation error otherwise.
We further develop an orthogonal estimator for the active blockwise components and establish functional $L_2$ guarantees for both the blockwise estimators and the reconstructed global HDRS. 
Experiments on synthetic and semi-synthetic data show improved robustness and accuracy under limited overlap and increasing treatment dimension.
\end{abstract}

% \footnote{
% Our code is available at \url{https://github.com/WeilinChen507/ANOVA-causal-effect-estimation-under-limitied-overlap} and \url{https://github.com/DMIRLAB-Group/ANOVA}.}

\section{Introduction}

Many real-world interventions are naturally represented by a vector of continuous treatments, such as drug combinations~\citep{fisusi2019drug}, multi-product pricing~\citep{guo2025multiproduct}, and resource allocation~\citep{du2026feasible}.
In such settings, the primary causal estimand of interest is not a scalar treatment effect, but the heterogeneous dose-response surface (HDRS) 
$\Phi(\t,\x) = \bE [ Y(\t)|\X = \x ]$
which describes how the potential outcome $Y(\t)$ changes across treatment levels $\t$ for units with covariates $\x$.
Unlike binary-treatment CATE estimation, learning the HDRS requires recovering a high-dimensional response surface over the joint treatment space.

Most existing methods focus on binary or single continuous treatments~\citep{kennedy2017non, wager2018estimation, bica2020estimating, johansson2022generalization, wang2022generalization},
while recent work has begun to consider multiple continuous treatments.
Specifically,~\cite{schweisthal2023reliable} propose a varying-coefficient network for multiple continuous treatments while focusing on reliable policy learning over the overlap-trimmed region.
\cite{zhu2024contrastive, zhu2025learning} adapt balancing techniques to improve HDRS estimation.
These methods improve predictive accuracy or avoid poorly supported regions, but do not address recovery of the global HDRS when the joint treatment distribution has limited support.

The multiple-treatment setting creates two related challenges.
First, even within supported regions, nonparametric estimation becomes increasingly difficult as the treatment dimension grows \cite{Colangelo02012026}. 
Second, more fundamentally, HDRS is no longer identifiable from observational data on the regions of treatment combinations with zero conditional density \cite{petersen2012diagnosing}.
Both challenges become more severe in higher dimensions.
This raises a natural question: 
\textbf{can we instead identify and estimate well-supported lower-dimensional causal surfaces, and reconstruct the global target from them?}

\begin{figure*}
    \centering
    \includegraphics[width=\linewidth]{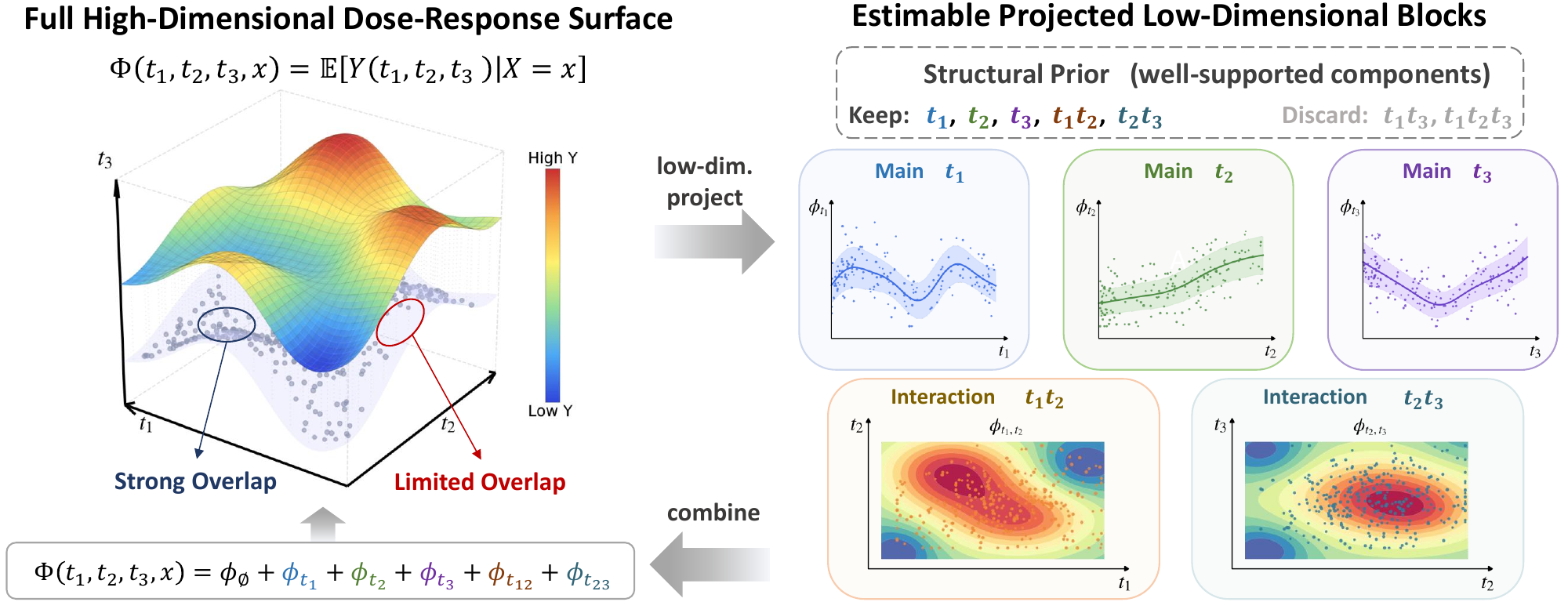}
    \caption{Illustration of the proposed low-dimensional projection strategy.
    A high-dimensional dose-response surface can be summarized through low-dimensional treatment blocks selected by structural prior.  
    Rather than requiring overlap over the full joint treatment space, 
    estimating each projected block only requires support over a lower-dimensional treatment subspace.}
    \label{fig: intuition}
\end{figure*}

A key observation is that, in many real-world applications, HDRS often exhibits structured low-order interactions rather than unrestricted high-order dependence.
\noindent\textbf{Example: Hotel room pricing.}
A hotel may jointly adjust the prices of standard, deluxe, and suite rooms.
Each price may affect revenue, while interactions may arise as guests substitute
between room types. 
For example, the effect of the standard-room price may depend on the deluxe-room price. 
If substitution is concentrated between similar room types, the response surface may be approximated using main effects and pairwise interactions between neighboring types. 
Under this structure, the high-dimensional HDRS can be represented, exactly or approximately, by a sparse collection of low-dimensional treatment blocks.

% \noindent\textbf{Example: Ride-hailing pricing.} A platform may jointly adjust the continuous price multipliers of economy, standard, and luxury services.
% Each price may have its own main effect on the outcome, while cross-tier interactions arise from passenger substitution between services. 
% Such substitution is typically stronger between neighboring tiers: for example, changing the price of economy service is more likely to shift demand toward standard service than toward a distant luxury tier. 
% This motivates retaining main effects and adjacent pairwise interactions while omitting distant or higher-order interactions.
% Under such a structure, the high-dimensional HDRS could be represented, exactly or approximately, by a sparse collection of low-dimensional treatment blocks.

We formalize this idea through a blockwise causal decomposition, shown in Fig.~\ref{fig: intuition}.
Rather than directly estimating the full HDRS, we introduce projected causal surfaces defined on low-dimensional treatment subsets, which induce an exact decomposition of the global HDRS.
We then impose a structural prior selecting a sparse family of active blocks.
Under exact block sparsity, the retained components reconstruct the global surface exactly.
Under approximate sparsity, the omitted components yield an explicit structural approximation error.
Because each retained component is defined over a low-dimensional treatment subset, its identification and estimation require only block-level rather than full-dimensional overlap. 
Overall, our contributions are as follows:

% Structural assumptions on treatment interactions do not change the target itself, but constrain its decomposition to a sparse family of active low-dimensional blocks.
% As a result, the original identification and estimation problem over the full treatment space is reduced to a structured collection of lower-dimensional causal learning tasks, weakening the required overlap condition from the full treatment vector to the active blocks.
\begin{itemize}%[leftmargin=16pt, itemsep=2pt]    
    \item     \item We introduce an exact decomposition of the global HDRS into blockwise components, and show that, under block sparsity, reconstruction requires overlap only over the retained low-dimensional blocks.
    % Combined with a treatment-induced prior over active blocks, the original full-dimensional problem is reduced to a structured collection of lower-dimensional causal learning tasks, which fundamentally weaken the global overlap condition to the lower-dimensional local overlap condition.
    \item We develop orthogonal signals and a grid-stacked estimation
    procedure for learning the active components and reconstructing the
    global surface.
    \item We establish functional $L_2$ guarantees separating second-stage estimation error, nuisance-product remainders, structural approximation error, and smoothing bias.
    % for both the blockwise estimators and the reconstructed global HDRS, including both the nuisance estimation error and structural approximation error.
\end{itemize}

\section{Related Work
\footnote{We provide detailed related work in Appendix A.}
}

\textbf{Multiple continuous treatments and limited overlap.}
Recent methods estimate HDRS under multiple continuous treatments through generalized propensity scores~\cite{EGGER201332}, representation balancing~\cite{zhu2024contrastive,zhu2025learning} or varying-coefficient networks~\cite{schweisthal2023reliable}.
To further address limited overlap, existing methods typically restrict estimation and policy optimization to sufficiently supported regions~\cite{schweisthal2023reliable}, or replace the original target with a better-supported estimand, such as propensity-trimmed surface~\cite{branson2023causal} and the feasible dose–response curve~\cite{bao2025addressing}.
In contrast, we retain the global HDRS as the target, and impose an
explicit block-structural assumption, enabling exact reconstruction under
block sparsity and approximation otherwise using only block-level overlap.

\textbf{Orthogonal learning and structured decomposition.}
Orthogonal learners estimate heterogeneous treatment effects using pseudo-outcomes or residualized objectives that reduce sensitivity to nuisance estimation error~\cite{nie2021quasi,curth2021nonparametric,kennedy2023towards}.
However, they mainly focus on binary or single continuous treatments and do not address the high-dimensional joint-support problem induced by multiple continuous
treatments. 
We extend this principle by constructing orthogonal signals for
low-dimensional blockwise response surfaces and reconstructing the global
HDRS from the learned components. 
Our structural construction is related to functional ANOVA and M\"obius decompositions under dependent inputs~\cite{hooker2007generalized,rahman2014generalized}, but uses the block structure specifically to weaken the required full-dimensional overlap into local overlap over low-dimensional blocks.

\section{Estimand and Decomposition}

\subsection{Estimand and Assumption}

Let $O=(\X,\T,Y) \sim P$, where covariates $\X \in \mathcal X$, outcome $Y \in \bR$ ,and treatment vector $\T \in \bR^k$. 
% Let $T_j \in \bR$ denote the $j$-th treatment coordinate for $j \in [k] := \{1,\dots,k\}$, and let $\t_S$ denote the treatment subvector indexed by $S$.
We leverage the potential outcome framework \cite{rubin1978bayesian}
The potential outcome under treatment value $\t$ is denoted by $Y(\t)$.
Let $[k]:=\{1,\dots,k\}$.
To avoid ambiguity, $\T_A$ denotes the corresponding random treatment subvector and $\mathcal T_A$ its domain, while $\t_A$ denotes a generic fixed treatment value and, when used as a surface argument, its evaluation point.
We reserve $\u_A$ for dummy integration variables.
For $B\subseteq A$, $\t_B=(\t_A)_B$ denotes the projection of $\t_A$ onto the coordinates indexed by $B$.

In this paper, our \textbf{task} is to identify and estimate the heterogeneous dose-response surface (HDRS) defined as
\begin{equation}
\Phi(\t,\x) := \bE[Y(\t)\mid \X=\x].
\end{equation}
Throughout, we impose the following assumptions \cite{Imai01092004,kennedy2017non}.
\begin{assumption}[Consistency] \label{asmp: m consistency}
If $\T=\t$, then $Y=Y(\t)$.
\end{assumption}

\begin{assumption}[Unconfoundedness] \label{asmp: m uncon}
$\forall \t$, $Y(\t) \perp\!\!\!\perp \T \mid \X$.
\end{assumption}

We also define the observed regression surface
\begin{equation}
\mu(\t,\x) := \bE[Y\mid \T=\t,\X=\x],
\end{equation}
and let $g(\t|\x):=f(\t \mid \x)$ denote the conditional joint treatment density.

Without an additional overlap condition, i.e., $g(\t|\x)>0$, $\Phi(\t,\x)$ and $\mu(\t,\x)$ should be regarded as distinct objects: unconfoundedness alone does not identify the counterfactual surface $\Phi$ at treatment values that are not observed with positive conditional density.
Thus, the identification problem is not only statistical but also geometric, since it depends on which parts of the treatment space are supported by the observed assignment mechanism.

\subsection{Blockwise projected causal surfaces}

Direct estimation of the unrestricted $k$-dimensional surface $\Phi(\t,\x)$ is difficult in high dimensions.

For each $S \subseteq [k]$, let $ g_S(\t_S\mid \x) := f_{\T_S \mid \X}(\t_S\mid \x)$ denote the observed treatment-assignment density with $g_{[k]}=g$ and the convention $g_\emptyset\equiv1$.
We then define the blockwise projected causal surface
\begin{equation}
\eta_{S,r}(\t_S,\x)
=
\int
\Phi\bigl( (\t_S,\u_{-S}),\x \bigr)\,r_S(\u_{-S}\mid \t_S,\x)\,d\u_{-S},
\end{equation}
where $r_S(\u_{-S}\mid \t_S,\x)$ is a reference law for averaging over the complement coordinates.
This object is still causal, but lower-dimensional. It averages the full surface over coordinates outside $S$, while preserving heterogeneity with respect to $\X=\x$.  For the empty block, we use the convention
$ \eta_{\emptyset,r}(\x) :=
\int \Phi(\t,\x)r_\emptyset (\t\mid \x)\,d\t$.

For a general reference law, identification requires that $r$ only averages
over treatment combinations that are supported by the observed assignment
mechanism.

\begin{assumption}[Reference-law support] \label{asmp: m rlaw support}
For every block $S\subseteq[k]$, $g_S(\t_S\mid \x)>0$ for a.e. $(\t_S,\x)$ of interest. Moreover, for a.e. $\u_{-S}$,
\[
r_S(\u_{-S}\mid \t_S,\x)>0
\ \Longrightarrow\
g(\t_S,\u_{-S}\mid \x)>0.
\]
\end{assumption}

\begin{proposition}[Identification of reference-law projected surfaces]
\label{prop:reference_law_identification}
Fix $S\subseteq [k]$.
Under Assumptions~\ref{asmp: m consistency}, \ref{asmp: m uncon}, and
\ref{asmp: m rlaw support}, for a.e. $(\t_S, \x)$ of interest,
\begin{equation}
\eta_{S,r}(\t_S,\x)
=
\int
\mu(\t_S,\u_{-S},\x)
\,r_S(\u_{-S}\mid \t_S,\x)\,
d\u_{-S}.
\end{equation}
\end{proposition}
Proof is given in Appendix C.
Proposition \ref{prop:reference_law_identification} directly states the identification result for the projected causal surface.
To obtain a regularized target suitable for local estimation, let
$K_S$ be an integrable kernel on $\mathbb R^{|S|}$ and define $ K_{S,h}(\u) := h^{-|S|}K_S(\u/h)$. For an evaluation point $\t_S \in\mathcal T_S$, define the smoothed
projected surface
\begin{equation}
\eta_{S,h,r}(\t_S,\x)
=
\int
K_{S,h}(\u_S-\t_S)\,\eta_{S,r}(\u_S,\x)\,d\u_S.
\end{equation}

An important special case is the full block $S=[k]$.
Since the complement of $[k]$ is empty, no averaging is performed, and therefore
$\eta_{[k],r}(\t,\x)=\Phi(\t,\x)$ for any choice of reference law $r$.
Accordingly, its smoothed version is
\begin{equation}
\eta_{[k],h,r}(\t,\x)
=
\int
K_{[k],h}(\u-\t)\,\Phi(\u,\x)\,du
=:
\Phi_h(\t,\x),
\end{equation}
again for any $r$.
Thus, the full-block member of the projected family is exactly the smoothed HDRS.
This identity provides the link between the blockwise surfaces and the global target used in the decomposition below.

\subsection{Blockwise decomposition and global reconstruction}

The collection of smoothed projected surfaces induces a hierarchical
decomposition through M\"obius inversion on the subset lattice \cite{Rota1987,kuo2010decompositions}. 
For the empty block, define
\begin{equation}
\phi_{\emptyset,h,r}(\x) := \eta_{\emptyset,r}(\x).
\end{equation}
For any nonempty $A\subseteq [k]$, define recursively
\begin{equation}
\phi_{A,h,r}(\t_A,\x)
=
\eta_{A,h,r}(\t_A,\x)
-
\sum_{B\subsetneq A}\phi_{B,h,r}(\t_B,\x).
\end{equation}
By construction,
\begin{equation} \label{eq: recursive eta}
\eta_{A,h,r}(\t_A,\x)
=
\sum_{B \subseteq A}\phi_{B,h,r}(\t_B,\x).
\end{equation}

\begin{proposition}[Reference-law-specific reconstruction]
\label{prop:global_reconstruction}
Fix any collection of reference laws $r$. Then the smoothed global target satisfies
\begin{equation}
\Phi_h(\t,\x)
=
\eta_{[k],h,r}(\t,\x)
=
\sum_{A \subseteq [k]}\phi_{A,h,r}(\t_A,\x).
\end{equation}
\end{proposition}
Proof is given in Appendix D.
Proposition~\ref{prop:global_reconstruction} shows that the global target $\Phi_h$ can be represented through a block decomposition induced by any chosen reference law.
The reference law does not affect the full-block target itself, but it does affect the lower-order projected surfaces $\eta_{A,h,r}$ and their associated block components $\phi_{A,h,r}$.
In this sense, $r$ determines how the global target is decomposed, not what the global target is.

For a proper block $S\subsetneq[k]$, the reference-law support condition can be weaker than full-dimensional overlap because it is imposed only on treatment combinations receiving positive weight under $r_S$. Importantly, Proposition~2 is an algebraic decomposition and does not by itself eliminate the need for full overlap. Exact reconstruction using all blocks still includes the full-block target $\eta_{[k],h,r}=\Phi_h$. 
The gain under limited overlap arises after imposing a structural restriction under which high-order components are zero or negligible, allowing the global surface to be reconstructed or approximated using only identifiable low-dimensional blocks. 
We develop this restriction under the natural reference law in the next section.

\section{Structural Block Priors and Global Surface Estimation}

In this section, we specialize to the natural reference law induced by the observed treatment distribution and impose a structural prior on the retained blocks.
Under exact block sparsity, this reduces identification of the smoothed HDRS to low-dimensional projected surfaces satisfying block-level overlap. 
Under approximate sparsity, the same construction yields a structured approximation with an explicit residual. 
We then develop orthogonal estimators for the retained block components and combine them to reconstruct the global surface.

For each $S\subseteq[k]$, define the natural reference law as
\begin{equation}
r_S^g(\u_{-S}\mid \t_S,\x):=f_{\T_{-S}\mid \T_S,\X}(\u_{-S}\mid \t_S,\x),
\end{equation}
whenever $g_S(\t_{S}\mid \x)>0$.
We use the subscript $g$ to denote projected surfaces induced by the specific reference law.
Next, we show this choice reduces each projected
surface to a block-level outcome regression, making low-dimensional
estimation possible.

\subsection{Active block families  and dimension reduction}

Under the natural law, Proposition~\ref{prop:global_reconstruction} becomes
\begin{equation}
\Phi_h(\t,\x)=\sum_{A\subseteq [k]}\phi_{A,h,g}(\t_A,\x).
\end{equation}
Let $\mathcal F \subseteq 2^{[k]}$ be a block family of retained treatment block, with $\emptyset \in \mathcal F$. Its downward closure is defined as 
$\operatorname{cl}(\mathcal F) := \left\{ B\subseteq[k]:
B\subseteq A
\text{ for some }A\in\mathcal F \right\}$. 
Further we define the structured smoothed surface 
\begin{equation}
\Phi^{\mathcal F}_h(\t,\x)=\sum_{A \in {\mathcal F} }\phi_{A,h,g}(\t_A,\x).
\end{equation}
If $\phi_{A,h,g} =0$ for all $A\notin \mathcal F$, then
$\Phi^{\mathcal F}_h(\t,\x) = \Phi_h$ and the retained blocks reconstruct the smoothed HDRS exactly. 
\paragraph{Role of the block family.}
Similar in spirit to structural component selection
in model compression \cite{NEURIPS2018_55a7cf9c},
the family $\mathcal F$ specifies which M\"obius components are retained and may be chosen using domain knowledge or a prespecified interaction order.
We do not require it to equal the true active family. 
Because these components are induced by the reference law, they need not coincide exactly with interaction terms in a structural outcome model (see Appendix J).
Its downward closure is needed because constructing a component indexed by $A$ recursively uses all projected surfaces indexed by $B\subseteq A$. 
A misspecified family therefore does not invalidate estimation, but introduces the explicit approximation error as
\begin{equation*}
    R_{\mathcal F,h}(\t,\x) := \Phi_h(\t,\x)-\Phi_h^{\mathcal F}(\t,\x)
    = \sum_{A \notin \mathcal F} \phi_{A,h,g}(\t_A,\x).
\end{equation*}
Thus, $R_{\mathcal F,h}=0$ under exact block sparsity, whereas $R_{\mathcal F,h}$ quantifies misspecification under approximate sparsity.

Three useful examples are 
\begin{itemize}
    \item $\mathcal F_{\mathrm{main}}=\{\emptyset\}\cup\{\{j\}:1\le j\le k\}$ that retains only main-effect components.
    \item $\mathcal  F_{\mathrm{adj}}=\mathcal F_{\mathrm{main}}\cup\{\{j,j+1\}:1\le j\le k-1\}$ that additionally retains adjacent pairwise components.
    \item $\mathcal F_{\mathrm{pair}} = \mathcal F_{\mathrm{main}} \cup
    \bigl\{ \{i,j\}:1\le i<j\le k \bigr\}$ that additionally retains all pairwise components.
\end{itemize}
The hotel room pricing example in Introduction motivates $\mathcal F_{\mathrm{adj}}$ as a simple working family, as guest substitution
may be stronger between similar room types.

Under such a prior, estimation of the global surface is reduced to estimation of a collection of low-dimensional block surfaces, which benefits estimation.
For example, if the active blocks are at most pairs, the nominal local effective sample size scales as $nh^2$ instead of $nh^k$.

\subsection{Natural-law reduction and block-level support}

The natural law reduces each projected causal surface to an
observable block-level regression. Define
\begin{equation}
\bar{\mu}_S(\t_S,\x)=\bE[Y\mid \T_S=\t_S,\X=\x],
\end{equation}
with $\bar{\mu}_{\emptyset}(\x)=\bE[Y\mid \X=\x]$.
Under Assumptions~\ref{asmp: m consistency}-\ref{asmp: m rlaw support}, 
\begin{equation}
\begin{aligned}
& \eta_{S,g}(\t_S,\x) 
\\ =&  \int \mu(\t_S,\u_{-S},\x) f_{\T_{-S}\mid\T_S,\X}(\u_{-S}\mid \t_S,\x) \,d\u_{-S}
\\ =& \bar\mu_S(\t_S,\x).
\end{aligned}
\end{equation}
Consequently,
\begin{equation}
\eta_{S,h,g}(\t_S,\x)
=
\int
K_{S,h}(\u_S-\t_S)\,\bar{\mu}_S(\u_S,\x)\,d\u_S.
\end{equation}
Hence, identification of natural-law projected surface requires only the block-level estimation $\bar\mu_S$.
It is therefore natural to require overlap condition only on the blocks.
\begin{corollary}[Identification under block-level overlap]
\label{corol: identification}
    Let the retained block family be $\mathcal F$ and suppose Assumptions~\ref{asmp: m consistency} and \ref{asmp: m uncon} hold.
    If block-level overlap holds a.e., i.e., $\forall S\in \operatorname{cl}(\mathcal F), g_S(\t_S\mid \x)>0$ for a.e. $(\t_S,\x)$ of interest, then $\Phi_h^{\mathcal F} (\t,\x)$ is identifiable a.e. Moreover, under exact block sparsity, i.e., $\phi_{A,h,g} =0$ a.e. for every $A \notin \mathcal F$, we have $\Phi^{\mathcal F}_h(\t,\x) = \Phi_h(\t,\x)$, i.e., $\Phi_h(\t,\x)$ is identifiable a.e.
\end{corollary}
Proof is given in Appendix E. This block-level overlap condition is substantially weaker than unrestricted overlap whenever the active blocks are lower-dimensional.
In particular, a marginal block density may remain positive even when large portions of the joint treatment space have no support.

\subsection{Orthogonal pseudo-outcomes for block surfaces}

In this section, inspired by existing DR-learner-style estimator \cite{kennedy2023towards} we construct orthogonal pseudo-outcomes from the efficient influence functions (EIFs) of the corresponding marginal scalar functionals under natural law. For a projected block $S$ and a component block $A$, define
\begin{equation}
\begin{aligned}
\Psi_{S,h,g}(\t_S) & = \bE[\eta_{S,h,g}(\t_S,\X)],
\\
\Theta_{A,h,g}(\t_A) & = \bE[\phi_{A,h,g}(\t_A,\X)].
\end{aligned}
\end{equation}
% We then derive their EIFs in the following proposition.

\begin{proposition}[EIFs and orthogonal signals] 
\label{prop: eif}
Assume $\E[Y^2]<\infty$, $K_S\in L_1\cap L_2$, and local overlap holds on the kernel neighborhood of $\t_S$.
For nonempty $S\subseteq[k]$, let
\begin{equation}
\begin{aligned}
\Gamma^{\eta}_{S,h,g}(O;\t_S) := & \frac{ K_{S,h}(\T_S-\t_S) }{ g_S(\T_S\mid \X) } \{Y-\bar\mu_S(\T_S,\X)\}
\\&  + \eta_{S,h,g}(\t_S,\X).
\end{aligned}
\end{equation}
Then, $
\varphi_{S,h,g}^{\eta} (O;\t_S) = \Gamma^{\eta}_{S,h,g}(O;\t_S) - \Psi_{S,h,g}(\t_S)
$ is the EIF of $\Psi_{S,h,g}(\t_S)$ 
and 
$ \E\!\left[\Gamma^{\eta}_{S,h,g}(O;\t_S)\mid \X=\x\right] = \eta_{S,h,g}(\t_S,\x)$.

For the component surfaces, for the empty component, define 
$ \Gamma^{\phi}_{\emptyset,h,g}(O):=\Gamma^{\eta}_{\emptyset,h,g}(O)=Y$, 
and for the nonempty component $A \subseteq [k]$, recursively define
\begin{equation}
\begin{aligned}
 \Gamma^{\phi}_{A,h,g}(O;\t_A)
:= \Gamma^{\eta}_{A,h,g}(O;\t_A) - \sum_{B\subsetneq A}\Gamma^{\phi}_{B,h,g}(O;\t_B).
\end{aligned}
\end{equation}
Then $\varphi^{\phi}_{A,h,g}(O;\t_A) = \Gamma^{\phi}_{A,h,g}(O;\t_A)-\Theta_{A,h,g}(\t_A)$
is the EIF for \(\Theta_{A,h,g}(\t_A)\), 
and  $ \E\!\left[\Gamma^{\phi}_{A,h,g}(O;\t_A)\mid \X=\x\right] = \phi_{A,h,g}(\t_A,\x)$.
\end{proposition}
Proof is given in Appendix F.
In Proposition \ref{prop: eif}, the uncentered quantities $\Gamma^\eta_{S,h,g}$ and $\Gamma^\phi_{A,h,g}$ serve as pseudo-outcomes, also called orthogonal signals, for the corresponding conditional surfaces.
To be clear, let $\widetilde\mu_S$ and $\widetilde g_S$ be arbitrary nuisance functions. Then
\begin{equation}
\begin{aligned}
&\mathbb E\!\left[
\Gamma^\eta_{S,h}
(O;\t_S;\widetilde\mu_S,\widetilde g_S)
\mid \X=\x
\right]
-
\eta_{S,h,g}(\t_S,\x) \\
 =&
\int
K_{S,h}(\u_S-\t_S)
\frac{g_S(\u_S\mid \x)-\widetilde g_S(\u_S\mid \x)}
     {\widetilde g_S(\u_S\mid \x)}
     \\& \qquad \qquad 
\{\bar\mu_S(\u_S,\x)-\widetilde\mu_S(\u_S,\x)\}
\,d\u_S.
\end{aligned}
\end{equation}
Hence the conditional bias vanishes if either nuisance function is
correctly specified and is second order when both are consistently
estimated. The recursive component signal inherits the corresponding
product-form remainders over its sub-blocks.
Following Proposition \ref{prop: eif}, we design our estimation algorithm in the next section.

\subsection{Grid-stacked orthogonal estimation}

For each projected block $S\in\operatorname{cl}(\mathcal F)$, we cross-fit the nuisance functions $\bar\mu_S$ and $g_S$ and construct $\widehat\Gamma^\eta_{S,h,g}$ on a projection-compatible treatment grid with arbitrary learners.
The grids are projection-compatible in the sense that, for every
$B\subseteq A$, the projection of an $A$-grid point onto $B$ is
contained in the corresponding $B$-grid.
Then for each $A\in\operatorname{cl}(\mathcal F)$, we then recursively construct the component pseudo-outcomes $\widehat\Gamma^\phi_{A,h,g}$.
A second-stage learner regresses the pseudo-outcomes for each active component $A\in\mathcal F$ on $(\t_A,\X)$, once again with arbitrary learners, and the global surface is reconstructed as
\begin{equation}
    \widehat\Phi_h^{\mathcal F}(\t,\x) =
\sum_{A\in\mathcal F}
\widehat\phi_{A,h,g}(\t_A,\x).
\end{equation}
The complete procedure is provided in Appendix H. We also introduce an heuristic  strategy to select the unknown family $\mathcal{F}$ in Appendix J.

\section{Theoretical Analysis}

In this section, we study the functional error of the reconstructed estimator $\widehat{\Phi}^{\mathcal F}_h$ under the natural reference law. Let $Q$ be a probability measure on the full treatment space, and let $Q_A$ denote its marginal on the coordinates indexed by $A$. We then evaluate the full and blockwise surfaces in $L_2(P_X \times Q)$ and $L_2(P_X \times Q_A)$, respetively.
Let $\widehat{\mathcal N}$ denote the collection of cross-fitted nuisance estimators, and define 
\begin{equation}
\widetilde\phi_{A,h,g}(\t_A,\x)
:=
\mathbb E\!\left[
\widehat\Gamma^\phi_{A,h,g}(O;\t_A)
\mid \X=\x,\widehat{\mathcal N}
\right],
\end{equation}
where the expectation is taken over a fresh observation, conditional on the fitted nuisance functions.
We further define the structural approximation error as
\begin{equation}
    B_{\mathcal F,h} := \|R_{\mathcal F,h}\|_{L_2(P_X\times Q)} = \|\Phi_h^{\mathcal F}-\Phi_h\|_{L_2(P_X\times Q)}.
\end{equation}

\begin{assumption}[Error Rate Assumptions] \label{asmp: rate}
    Suppose
    \begin{enumerate}[label=\textbf{\arabic*}, ref=4.\arabic*, leftmargin=10pt]
    \item (Cross-fitting) \label{asmp: cross fit}
        On each evaluation fold, the nuisance estimators
        $\widehat{\bar\mu}_A$ and $\widehat g_A$ are trained on observations outsie that fold.
        
        \item (Block positivity) \label{asmp: Block positivity}
        For every nonempty $A \in\operatorname{cl}(\mathcal F)$, there exist constants
        $c_A,c_A'>0$ such that $  g_A(\t_A\mid \x)\ge c_A$ and $\widehat g_A(\t_A\mid \x)\ge c_A'$ for a.e. $\x$ and a.e. $\u_A$ in the kernel neighborhoods of $\supp(Q_A)$.
        % almost everywhere.
        
        \item (Kernel and moment regularity) \label{asmp: Kernel condition}
        % For every nonempty $A\in\operatorname{cl}(\mathcal F)$,
        % $K_A$ is integrable and compactly supported, with $\|K_{A,h}\|_{L_1}=\|K_A\|_{L_1}<\infty$. 
        For every nonempty $A\in \operatorname{cl}(\mathcal F)$, $K_A\in L_1\cap L_2$ and is compactly supported with $\|K_{A,h}\|_{L_1}=\|K_A\|_{L_1}<\infty$.. Moreover, $\E[Y^2]<\infty$.
        
        \item (Evaluation law) \label{asmp: Evaluation law}
        Assume that for every $A \in \operatorname{cl}(\mathcal F)$, $Q_A$ has a bounded density $q_A$.
        
        \item (Nuisance rates) \label{asmp: Nuisance rates}
        For every nonempty $A \in\operatorname{cl}(\mathcal F)$, there exist sequences
        $a_{A,n},b_{A,n}\to0$ such that
        \begin{equation}
        \|\widehat{\bar\mu}_A-\bar\mu_A\|_{L_4(P_X\times\lambda_A)}
        =
        O_p(a_{A,n}),
        \end{equation}
        \begin{equation}
        \|\widehat g_A-g_A\|_{L_4(P_X\times\lambda_A)}
        =
        O_p(b_{A,n}),
        \end{equation}
        where $\lambda_A$ is Lebesgue measure restricted to a bounded region containing the kernel neighborhoods of $\operatorname{supp}(Q_A)$.
        
        \item (Second-stage rate) \label{asmp: Second rate}
        For every $A \in \mathcal F$, the second-stage learner satisfies
        \begin{equation}
        \|\widehat\phi_{A,h,g}-\widetilde \phi_{A,h,g}\|_{L_2(P_X\times Q_A)}
        =
        O_p(r_{A,n,h}).
        \end{equation}
    \end{enumerate}
\end{assumption}

Assumption~\ref{asmp: cross fit}, the cross-fitting technique, is widely used in DR-learner style and orthogonal estimator \cite{chernozhukov2018double,nie2021quasi,foster2023orthogonal, kennedy2023towards,chen2025nonparametric}, which allows the fitted nuisance functions to be treated as fixed when analyzing each evaluation fold. 
Assumptions~\ref{asmp: Block positivity} and~\ref{asmp: Kernel condition} are used to control the inverse-density weghting and smoothing operators.
Assumptions~\ref{asmp: Nuisance rates} and~\ref{asmp: Second rate} separate first-stage estimation error from the error of regressing the pseudo-outcomes.

For notational convenient, for each $A \in \mathcal F$, define 
\begin{equation}
    \Delta_{A,n} := \sum_{\emptyset\ne B\subseteq A} a_{B,n}b_{B,n},
\end{equation}
with $\Delta_{\emptyset,n}=0$.
Under Assumption~\ref{asmp: rate}, we have the following Theorem \ref{theo: rate}.

\begin{theorem} [Functional $L_2$ error bounds] \label{theo: rate}
    Suppose Assumption~\ref{asmp: rate} holds. Then, we have, for every $A \in \mathcal F$ 
    \begin{equation}
        \|\widehat\phi_{A,h,g}-\phi_{A,h,g}\|_{L_2(P_X\times Q_A)}
        = O_p\left(
             r_{A,n,h}  + \Delta_{A,n}
        \right)
    \end{equation}
    which further implies
    \begin{equation}
        \|\widehat\Phi_h^{\mathcal F}-\Phi_h^{\mathcal F}\|_{L_2(P_X\times Q)}
        = O_p\left(  \sum_{A\in \mathcal  F}r_{A,n,h}  + \sum_{A\in \mathcal F} \Delta_{A,n}
        \right).
    \end{equation}
    Moreover, if for some $\beta, C>0$, $\|\Phi_h-\Phi\|_{L_2(P_X\times Q)} \le C h^\beta$,
    then we have
    \begin{equation}
    \begin{aligned}
        & \|\widehat\Phi_h^{\mathcal F}-\Phi  \|_{L_2(P_X\times Q)}
        \\ = & O_p\left(  \sum_{A\in \mathcal F} r_{A,n,h} + \sum_{A\in  \mathcal F}\Delta_{A,n} \right) +  B_{\mathcal F,h} +  O \left(  h^\beta \right).        
    \end{aligned}
    \end{equation}
\end{theorem}
Proof is given in Appendix G.
Theorem~\ref{theo: rate} shows how first- and second-stage errors propagate from the blockwise estimators to the reconstructed global surface. 
For an active block $A$, the estimation error consists of the second-stage oracle error $r_{A,n,h}$ and a sum of product remainders $a_{B,n}b_{B,n}$ over all nonempty sub-blocks $B\subseteq A$. 
The product form follows from the orthogonality of each projected-surface signal: an error in the outcome regression affects the pseudo-target only through its interaction with the treatment-density estimation error. 
Because each M\"obius component is recursively constructed from all of its lower-order projected surfaces, the error of $\widehat\phi_{A,h,g}$ accumulates the nuisance remainders associated with the entire downward closure of $A$.

Summing the componentwise bounds gives a functional $L_2(P_X\times Q)$ guarantee for the reconstructed structured surface $\widehat\Phi_h^{\mathcal F}$. 
The final bound further separates two approximation terms from the estimation errors: $B_{\mathcal F,h}$ measures the discrepancy induced by the structural block-family assumption, and $h^\beta$ represents the smoothing bias between $\Phi_h$ and the original HDRS $\Phi$. 
Consequently, under exact block sparsity, $B_{\mathcal F,h}=0$, if the second-stage errors and nuisance-product remainders vanish and the bandwidth is chosen such that $h\to0$, then the reconstructed estimator is consistent for the global HDRS in the functional $L_2(P_X\times Q)$ norm.
More importantly, all nuisances in the bound are associated with low-dimensional blocks in $\operatorname{cl}(\mathcal F)$. Thus, the guarantee relies on block-level rather than full-dimensional treatment overlap.

\begin{table*}[!t]
    \centering
    % \resizebox{\textwidth}{!}{
            \small
            \setlength{\tabcolsep}{1.6mm}
        	\begin{tabular}{@{}l|ccccc|ccc@{}}
			\toprule
			\textbf{Method} & $k=3$ & $k=4$ & $k=5$ & $k=10$ & $k=20$ & \textbf{IHDP} & \textbf{NEWS} & \textbf{MIMIC-IV} \\
			\midrule
			S-Learner & $1.701_{\pm .142}^{*}$ & $1.821_{\pm .119}^{*}$ & $1.835_{\pm .088}^{*}$ & $2.077_{\pm .059}^{*}$ & $2.210_{\pm .132}^{*}$ & $2.191_{\pm .052}^{*}$ & $2.370_{\pm .069}^{*}$ & $1.575_{\pm .052}^{*}$ \\
			GIKS-Vec & $3.321_{\pm .189}^{*}$ & $3.357_{\pm .095}^{*}$ & $3.366_{\pm .179}^{*}$ & $3.393_{\pm .167}^{*}$ & $3.535_{\pm .233}^{*}$ & $3.609_{\pm .288}^{*}$ & $2.723_{\pm .084}^{*}$ & $3.499_{\pm .234}^{*}$ \\
			ACFR-Vec & $1.380_{\pm .443}^{*}$ & $1.629_{\pm .288}^{*}$ & $1.791_{\pm .118}^{*}$ & $1.905_{\pm .087}^{*}$ & $\underline{1.972}_{\pm .138}$ & $\underline{1.982}_{\pm .105}^{*}$ & $2.027_{\pm .050}^{*}$ & $0.893_{\pm .025}^{*}$ \\
			CausalEGM-Vec & $\underline{0.631}_{\pm .493}$ & $\underline{1.090}_{\pm .107}^{*}$ & $1.370_{\pm .185}^{*}$ & $1.937_{\pm .175}^{*}$ & $2.208_{\pm .112}^{*}$ & $2.083_{\pm .106}^{*}$ & $2.143_{\pm .056}^{*}$ & $\underline{0.639}_{\pm .173}^{*}$ \\
			DCNet / DCNet-CP & $1.306_{\pm .053}^{*}$ & $1.438_{\pm .069}^{*}$ & $1.524_{\pm .104}^{*}$ & $2.978_{\pm .137}^{*}$ & $3.035_{\pm .255}^{*}$ & $2.016_{\pm .122}^{*}$ & $\underline{1.921}_{\pm .064}^{*}$ & $0.933_{\pm .088}^{*}$ \\
			CRNet & $0.800_{\pm .102}^{*}$ & $1.185_{\pm .077}^{*}$ & $1.318_{\pm .088}^{*}$ & $1.905_{\pm .194}^{*}$ & $2.457_{\pm .215}^{*}$ & $2.065_{\pm .175}^{*}$ & $1.991_{\pm .074}^{*}$ & $0.919_{\pm .152}^{*}$ \\
			WDBN & $0.824_{\pm .074}^{*}$ & $1.148_{\pm .085}^{*}$ & $\underline{1.287}_{\pm .085}^{\dagger}$ & $\underline{1.895}_{\pm .207}^{*}$ & $2.410_{\pm .142}^{*}$ & $2.062_{\pm .145}^{*}$ & $2.020_{\pm .155}^{*}$ & $0.787_{\pm .089}^{*}$ \\
			\midrule
			Ours & $\mathbf{0.601}_{\mathbf{\pm .094}}$ & $\mathbf{0.863}_{\mathbf{\pm .055}}$ & $\mathbf{1.184}_{\mathbf{\pm .152}}$ & $\mathbf{1.402}_{\mathbf{\pm .156}}$ & $\mathbf{1.909}_{\mathbf{\pm .297}}$ & $\mathbf{1.303}_{\mathbf{\pm .115}}$ & $\mathbf{1.554}_{\mathbf{\pm .087}}$ & $\mathbf{0.546}_{\mathbf{\pm .046}}$ \\
			% \midrule
			% \textbf{Improv.} & $+4.9\%$ & $+20.8\%$ & $+8.0\%$ & $+26.0\%$ & $+3.2\%$ & $+34.3\%$ & $+19.1\%$ & $+14.6\%$ \\
			\bottomrule
		\end{tabular}    
    % }
    \caption{MISE (mean $\pm$ standard deviation) on synthetic datasets with varying treatment dimension and semi-synthetic datasets. We bold the best result and underline the best baseline. Note: Superscripts $^\dagger$ and $^{*}$ denote (marginal) significance compared with the baseline at $p<0.10$ and $0.05$, respectively, using one-sided exact paired sign-flip permutation tests.}
    \label{tab: treatment-dimension}
    % \parbox{\textwidth}{\footnotesize
    % \textit{}
    % }
\end{table*}

\section{Experiments}

To validate the effectiveness of our method and the correctness of the theories, we conduct experiments on several semi-synthetic datasets. To be clear, we answer the following research questions (RQs) in this section:

% \noindent\textbf{RQ1:} Does our proposed method outperform baselines?

% \noindent\textbf{RQ2:} Is our proposed method robust to structural prior misspecification?

% \noindent\textbf{RQ3:} Is our proposed method robust to block weak overlap?

\begin{itemize}%[leftmargin=16pt, itemsep=2pt]
    \item \textbf{RQ1:} Does our proposed method outperform baselines?
    \item \textbf{RQ2:} Is our proposed method robust to structural prior misspecification?
    \item \textbf{RQ3:} Is our proposed method robust to block weak overlap?
    % \item \textbf{RQ4:} Is our proposed method robust to varying sample sizes?
\end{itemize}
Please see Appendix~I for addtional experiments regarding sample size, stree overlap test, and heuristic family selection.
\subsection{Experimental Setup}

% We only describe the necessary information about the setup due to the limited space. 
% Please refer to Appendix I for additional details.

\subsubsection{Datasets} 
Since ground-truth HDRSs are unavailable, in line with previous work~\cite{schweisthal2023reliable,zhu2024contrastive,zhu2025learning}, we evaluate our method on both controlled synthetic datasets and semi-synthetic datasets including IHDP~\cite{hill2011bayesian}, NEWS~\cite{pmlr-v48-johansson16}, and MIMIC-IV~\cite{johnson2023mimic}. 

% \textbf{Controlled synthetic and semi-synthetic datasets} 
To verify the theories, we generate data aligned well with our theoretical assumption. 
For controlled synthetic datasets, we use a parity-constrained treatment-assignment mechanism that removes half of the full-dimensional treatment cells while preserving positive singleton and pairwise marginals, resulting in a global limited overlap with local well overlap.
The outcomes are generated by heterogeneous main, adjacent-pair, and nonadjacent-pair components.
For semi-synthetic datasets, we reuse the original covariates from IHDP, NEWS, and MIMIC-IV and apply the same mechanism for generating treatments and outcomes.

Specifically, the parameter $k$ controls the dimensions of treatments, $\rho$ controls the block-level overlap where larger $\rho$ corresponds to weaker overlap, and $\alpha_{\mathrm{adj}}, \alpha_{\mathrm{nonadj}}$ control the coefficients of adjacent-pair and nonadjacent-pair components in outcome generation, respectively. 
Unless otherwise stated, we use $k=5$, $\rho=0.7$, and
$(\alpha_{\mathrm{adj}},\alpha_{\mathrm{nonadj}})=(1,0)$ as default setup. 
Controlled synthetic experiments additionally use $n=1000$. 
We vary one factor at a time over
$k\in\{3,4,5,10,20\}$,
$\rho\in\{0,0.4,0.7,0.85,0.9\}$, 
$(\alpha_{\mathrm{adj}},\alpha_{\mathrm{nonadj}}) \in \{(0,0), (0,1),(1,0),(1,1)\}$,
and
$n\in\{500,1000,2000,4000,5000\}$.

\subsubsection{Baselines and Implementation}
We compare against S-Learner using multilayer perceptrons~\cite{kunzel2019metalearners}, 
GIKS~\cite{nagalapatti2024continuous}, 
ACFR~\cite{kazemi2024adversarially},
CausalEGM~\cite{liu2024encoding},
DCNet~\cite{schweisthal2023reliable}, 
CRNet~\cite{zhu2024contrastive}, 
and WDBN~\cite{zhu2025learning}. 
Note that ACFR, GIKS, and CausalEGM are designed for single continuous treatment thus we adapt them to our setting, denoted as *-Vec.
Due to computational infeasibility, for $k \geq 10$, we replace the full coefficient tensor with a rank-64 canonical polyadic factorization \cite{kolda2009tensor}, denoted as DCNet-CP.

\subsubsection{Metric} Following existing work~\cite{zhu2024contrastive,zhu2025learning}, we report the full-domain integrated errors over the joint treatment space: 
$\text{MISE}=\frac{1}{n_{\text{test}}}\sum_{i=1}^{n_{\text{test}}} \int_{[0,1]^k}\{\widehat\Phi(\t,\x_i)-\Phi(\t,\x_i)\}^2\,d\t$,
% \begin{equation*}
%     \text{MISE}=\frac{1}{n_{\text{test}}}\sum_{i=1}^{n_{\text{test}}}
% \int_{[0,1]^k}\{\widehat\Phi(\t,\x_i)-\Phi(\t,\x_i)\}^2\,d\t
% \end{equation*}
which is approximated using the same $512$ scrambled Sobol points for all methods and $n_{\text{test}}=256$ test units. 
We report mean $\pm$ standard deviation over $10$ seeds. % formal seeds ($0$-$9$).
% Lower values are better.

\subsection{Experimental Analysis}

\subsubsection{RQ1: Overall performance and treatment dimensionality}
As shown in Tab.~\ref{tab: treatment-dimension}, our method achieves the lowest MISE across all five treatment dimensions and all three semi-synthetic datasets, significantly or marginally significantly outperforming all baselines in most cases. 
Specifically, for the synthetic datasets, the results show that, with increasing treatment dimensions, all methods become worse, reflecting the increasing difficulty of the task, while ours stably remains the best-performing method throughout.
Interestingly, the relatively simple method S-learner becomes better than most baselines at $k=20$,
which could contribute to the fact that the simpler method could generalize better than more specialized methods that introduce substantial estimation and optimization burdens in high-dimensional settings.
Further, across three semi-synthetic datasets, IHDP, NEWS, and MIMIC-IV, the improvements are also consistently significant, suggesting the effectiveness of our method. 
These results support the benefit of replacing direct high-dimensional surface estimation with low-dimensional blockwise learning.

% ============================================================
% Misspecification
% ============================================================
% \begin{table}[t]
% \centering
% \caption{
% MISE (mean $\pm$ standard deviation) under structural misspecification. The four DGP rows correspond to $(\alpha_{\mathrm{adj}},\alpha_{\mathrm{nonadj}})=(0,0),(1,0),(0,1),(1,1)$, respectively, while the estimator columns indicate the assumed block family. Struck-through entries denote that the assumed block family is structurally misspecified. The best results are bolded.}
% \label{tab: misspecification}
% \resizebox{.48\textwidth}{!}{
% \begin{tabular}{lccc}
% \toprule
% \textbf{ $(\alpha_{\mathrm{adj}},\alpha_{\mathrm{nonadj}})$} & $\mathcal F_{\mathrm{main}}$ &  $\mathcal F_{\mathrm{adj}}$ &  $\mathcal F_{\mathrm{pair}}$ \\
% \midrule
% (0,0) & $0.417\pm .163$ & $\mathbf{0.397\pm .092}$ & $0.506\pm .082$ \\
% (1,0) & \cancel{$1.421\pm .084$} & $1.222\pm .164$ & $\mathbf{1.156\pm .175}$ \\
% (0,1) & \cancel{$1.466\pm .111$} & \cancel{$1.425\pm .103$} & $\mathbf{1.159\pm .088}$ \\
% (1,1) & \cancel{$2.653\pm .160$} & \cancel{$2.073\pm .126$} & $\mathbf{1.938\pm .097}$ \\
% \bottomrule
% \end{tabular}
% }
% \end{table}

% ============================================================
% Table 6: Ten-seed structural misspecification
% ============================================================
\begin{table}[!h]
    \centering
    % \resizebox{\linewidth}{!}{
        % \small
        % \setlength{\tabcolsep}{1.5mm}
        \begin{tabular}{@{}lccc@{}}
            \toprule
            \textbf{$(\alpha_{\mathrm{adj}},\alpha_{\mathrm{nonadj}})$} & $\mathcal F_{\mathrm{main}}$ & $\mathcal F_{\mathrm{adj}}$ & $\mathcal F_{\mathrm{pair}}$ \\
            \midrule
            (0,0) & $0.420 _{\pm .127}$ & $\mathbf{0.395} _{\pm .086}$ & $0.457_{\pm .102}$ \\
            (1,0) & \cancel{$1.463 _{\pm .096}$} & $1.184 _{\pm .152}$ & $\mathbf{1.101} _{\pm .211}$ \\
            (0,1) & \cancel{$1.503_{\pm .140}$} & \cancel{$1.473_{\pm .132}$} & $\mathbf{1.239}_{\pm .137}$ \\
            (1,1) & \cancel{$2.744_{\pm .182}$} & \cancel{$2.122_{\pm .123}$} & $\mathbf{2.116}_{\pm .257}$ \\
            \bottomrule
        \end{tabular}
    % }
    \caption{
    MISE under structural misspecification. 
    Struck-through entries denote that the assumed block family is structurally misspecified. The best results are bolded.}
    \label{tab: misspecification}
\end{table}

\subsubsection{RQ2: Sensitivity to structural-prior misspecification}
Tab.~\ref{tab: misspecification} shows the trade-off between structural approximation and finite-sample estimation complexity.
Misspecification is most harmful when the assumed family omits necessary interactions.
However, a richer family is not uniformly preferable.
When the true surface is simple, estimating unnecessary pairwise components can increase error. When both adjacent and nonadjacent interactions are active, the simpler $\mathcal F_{\mathrm{adj}}$ remains competitive with $\mathcal F_{\mathrm{pair}}$, suggesting that its structural approximation error is partly offset by lower estimation complexity.
Overall, the results are consistent with our theoretical decomposition:
underspecification introduces approximation error, whereas over-specification may increase finite-sample estimation error.

% ============================================================
% Table 2: Varying overlap parameter 
% ============================================================
% \begin{table}[t]
% \centering
% \caption{MISE (mean $\pm$ standard deviation) under varying overlap parameter $\rho$. Larger $\rho$ corresponds to weaker overlap. Best results within each column are bold.}
% \label{tab: overlap}
% \resizebox{.48\textwidth}{!}{
% \begin{tabular}{lccccc}
% \toprule
% \textbf{Method} & $\rho=0$ & $\rho=0.4$ & $\rho=0.7$ & $\rho=0.85$ & $\rho=0.9$ \\
% \midrule
% S-Learner & $1.852\pm .069$ & $1.864\pm .079$ & $1.893\pm .085$ & $1.889\pm .089$ & $1.852\pm .065$ \\
% DCNet & $1.518\pm .066$ & $1.515\pm .107$ & $1.494\pm .107$ & $1.543\pm .083$ & $1.568\pm .105$ \\
% CRNet & $1.348\pm .093$ & $1.357\pm .115$ & $1.339\pm .053$ & $1.321\pm .073$ & $1.326\pm .077$ \\
% WDBN & $1.279\pm .071$ & $1.297\pm .072$ & $1.300\pm .050$ & $1.304\pm .068$ & $1.307\pm .078$ \\
% \midrule
% Ours & $\mathbf{1.185\pm .153}$ & $\mathbf{0.874\pm .046}$ & $\mathbf{1.222\pm .164}$ & $\mathbf{1.184\pm .135}$ & $\mathbf{1.153\pm .163}$ \\
% \bottomrule
% \end{tabular}
% }
% \end{table}

% ============================================================
% Table 5: Ten-seed overlap
% ============================================================
\begin{table}[!h]
    \centering
    \resizebox{1.\linewidth}{!}{
        % \small
        % \setlength{\tabcolsep}{.3mm}
        \begin{tabular}{@{}lccccc@{}}
			\toprule
			\textbf{Method} & $\rho=0$ & $\rho=0.4$ & $\rho=0.7$ & $\rho=0.85$ & $\rho=0.9$ \\
			\midrule
			S-Learner & $1.806_{\pm .077}^{*}$ & $1.821_{\pm .072}^{*}$ & $1.835_{\pm .088}^{*}$ & $1.837_{\pm .084}^{*}$ & $1.834_{\pm .072}^{*}$ \\
			GIKS-Vec & $3.406_{\pm .171}^{*}$ & $3.351_{\pm .184}^{*}$ & $3.366_{\pm .179}^{*}$ & $3.369_{\pm .139}^{*}$ & $3.370_{\pm .159}^{*}$ \\
            ACFR-Vec & $1.802_{\pm .187}^{*}$ & $1.783_{\pm .148}^{*}$ & $1.791_{\pm .118}^{*}$ & $1.791_{\pm .122}^{*}$ & $1.805_{\pm .112}^{*}$ \\
			CausalEGM-Vec & $1.328_{\pm .170}^{*}$ & $\underline{1.289}_{\pm .138}^{*}$ & $1.370_{\pm .185}^{*}$ & $1.427_{\pm .288}^{*}$ & $1.416_{\pm .270}^{*}$ \\
			DCNet & $1.529_{\pm .069}^{*}$ & $1.518_{\pm .108}^{*}$ & $1.524_{\pm .104}^{*}$ & $1.547_{\pm .085}^{*}$ & $1.575_{\pm .085}^{*}$ \\
			CRNet & $1.345_{\pm .102}^{*}$ & $1.338_{\pm .109}^{*}$ & $1.318_{\pm .088}^{*}$ & $1.323_{\pm .080}^{*}$ & $1.311_{\pm .081}^{*}$ \\
			WDBN & $\underline{1.304}_{\pm .096}^{*}$ & $1.300_{\pm .078}^{*}$ & $\underline{1.287}_{\pm .085}^{\dagger}$ & $\underline{1.308}_{\pm .107}^{*}$ & $\underline{1.302}_{\pm .108}^{*}$ \\
			\midrule
			Ours & $\mathbf{1.136}_{\mathbf{\pm .155}}$ & $\mathbf{0.902}_{\mathbf{\pm .087}}$ & $\mathbf{1.184}_{\mathbf{\pm .152}}$ & $\mathbf{1.141}_{\mathbf{\pm .121}}$ & $\mathbf{1.128}_{\mathbf{\pm .155}}$ \\
			% \midrule
			% \textbf{Improv.} & $+12.9\%$ & $+30.0\%$ & $+8.0\%$ & $+12.8\%$ & $+13.4\%$ \\
			\bottomrule
		\end{tabular}
    }
    \caption{MISE under varying overlap parameter $\rho$. We bold the best result and underline the best baseline.
    Note: Superscripts $^\dagger$ and $^{*}$ denote (marginal) significance compared with the baseline at $p<0.10$ and $0.05$, respectively, using one-sided exact paired sign-flip permutation tests.
    }
    \label{tab: overlap}
    % \vspace{.1cm}
    % \parbox{\linewidth}{\footnotesize \textit{}}
\end{table}

\subsubsection{RQ3: Robustness to weak overlap}
Tab.~\ref{tab: overlap} reports the comparison performance as $\rho$ increases, where larger $\rho$ means weaker block-level overlap.
Overall, our method achieves the lowest MISE at every overlap level, suggesting the effectiveness of ours.
Specifically, all methods perform stably or slightly worse as $\rho$ becomes larger.
This is reasonable since most of the baselines could deal with imbalance induced by weak overlap.
The gap between ours and baselines is not caused by the weak overlap, but caused by the global non-overlap.
This, once again, suggests that our methods can address the non-overlap problem, by 
decomposing the global surface estimation into several sub-surface estimations that do not require global overlap.

\section{Conclusion}

We study heterogeneous dose-response surface estimation with multiple continuous treatments under limited overlap. 
Our key idea is to replace direct estimation of the full high-dimensional surface with a reference-law-induced decomposition into low-dimensional blockwise components, combined with a structural prior over active treatment blocks.
This reduces both the effective dimension of the learning problem and the required overlap condition from the full treatment space to the active low-dimensional blocks and their sub-blocks.
We further develop orthogonal pseudo-outcomes and a grid-stacked two-stage estimator for learning the blockwise components and reconstructing the global surface.
Our analysis establishes functional $L_2$ guarantees that separate second-stage estimation error, product-form nuisance remainders, structural approximation error, and smoothing bias.
Overall, the proposed framework provides a principled way to replace full-dimensional overlap requirements with explicit low-dimensional structural assumptions in multiple-treatment causal surface estimation.

% \newpage

\section*{Ethical Statement}

This work focuses on methodological advances in causal effect estimation. All experiments are conducted on synthetic and semi-synthetic datasets, and the use of existing datasets complies with their respective data usage policies. No new human subject data are collected.

\section*{Acknowledgments}

R. Cai was supported by Natural Science Foundation of China (U24A20233), Guangdong Provincial Key Laboratory of Media Convergence and Digital Creativity (2026B1212020003), and CCF-DiDi GAIA Collaborative Research Funds (CCF-DiDi GAIA 202521).
Y. Yan was supported by the Guangdong Basic and Applied Basic Research Foundation (2024A1515011901).
H. Li was supported by the Shanghai General AI Foundation Models Program (No. 2025SHZDZX026D35) and the CCF-Kuaishou Large Model Explorer Fund (No. CCF-KuaiShou 2026018).
Z. Lin was supported by the Beijing Natural Science Foundation (No. L257007), and the Beijing Major Science and Technology Project (No. Z251100008425006).

\bibliography{ref}
% The preparation of these instructions and the \LaTeX{} and Bib\TeX{}
% files that implement them was supported by Schlumberger Palo Alto
% Research, AT\&T Bell Laboratories, and Morgan Kaufmann Publishers.
% Preparation of the Microsoft Word file was supported by IJCAI.  An
% early version of this document was created by Shirley Jowell and Peter
% F. Patel-Schneider.  It was subsequently modified by Jennifer
% Ballentine, Thomas Dean, Bernhard Nebel, Daniel Pagenstecher,
% Kurt Steinkraus, Toby Walsh, Carles Sierra, Marc Pujol-Gonzalez,
% Francisco Cruz-Mencia and Edith Elkind.

\appendix
\onecolumn

\setcounter{assumption}{0}
\setcounter{proposition}{0}
\setcounter{lemma}{0}
\setcounter{theorem}{0}
\setcounter{corollary}{0}
\setcounter{equation}{0}
\numberwithin{equation}{section}

\section{Detailed Related Work}

\textbf{Estimating continuous-treatment effects.}
Earlier statistical methods for single continuous treatments rely on generalized propensity score, outcome regression, or kernel smoothing. \cite{kennedy2017non} proposes a doubly robust nonparametric estimator for average-response estimation.
Deep-learning methods improve the flexibility of heterogeneous dose-response estimation through dosage-stratified prediction heads~\cite{schwab2020learning}, adversarial counterfactual learning~\cite{bica2020estimating, kazemi2024adversarially}, varying-coefficient networks~\cite{nievcnet}, gradient interpolation and kernel smoothing~\cite{nagalapatti2024continuous}, and generative encoding for dimension reduction and covariate adjustment~\cite{liu2024encoding}. 
Recent work further considers multiple-treatment settings.
\cite{zhu2024contrastive, zhu2025learning} propose utilizing contrastive representation learning to improve estimation accuracy.
However, with multiple treatments, the overlap condition becomes more challenging.
\cite{schweisthal2023reliable} extend varying-coefficient networks to model multiple treatments and avoid low-support regions during policy decision.
Different from them, we target the full heterogeneous response surface for multiple treatments and exploit a structured block representation to reduce its effective treatment dimension.

\textbf{Continuous-treatment effect estimation under limited overlap.}
Limited overlap is particularly severe for continuous and high-dimensional treatments, since the conditional treatment density can become very small over substantial parts of the treatment space.
Existing methods address this problem by restricting estimation and policy optimization on sufficiently supported regions~\cite{schweisthal2023reliable}, or by replacing the original target with a well-supported estimand, such as propensity-trimmed surface~\cite{branson2023causal} and the feasible dose–response curve~\cite{bao2025addressing}.
However, these strategies improve reliability but do not generally identify the original global response surface outside the supported region. 
Different from them, we retain the global HDRS as the final target, with a structural assumption allowing us only to rely on block-level overlap instead of the original full overlap.

\textbf{Orthogonal learning and structured functional decomposition.}
A growing line of work estimates heterogeneous treatment effects through
two-stage orthogonal learning, constructing pseudo-outcomes or residualized
objectives whose conditional expectations encode the target effect and then
learning heterogeneity via flexible regression
\cite{nie2021quasi,curth2021nonparametric,kennedy2023towards}.
These methods reduce sensitivity to nuisance estimation error, but mainly
focus on binary or single continuous treatments and do not address the
high-dimensional joint-support problem induced by multiple continuous
treatments. 
We extend this principle by constructing orthogonal signals for
low-dimensional blockwise response surfaces and reconstructing the global
HDRS from the learned components. 
Our structural construction is also related to functional ANOVA and M\"obius decompositions under dependent inputs \cite{hooker2007generalized,rahman2014generalized}. Different from them, we use the block structure to weaken the required overlap from the full treatment space to the retained low-dimensional blocks.

\section{Restating Estimand, Assumptions, and Theories}

For better readability, we first restate the estimand, the used assumptions, and all theories in our main text.

In this paper, our \textbf{task} is to identify and estimate the heterogeneous dose-response surface (HDRS) 
\begin{equation}
\Phi(\t,\x) = \bE[Y(\t)\mid \X=\x].
\end{equation}

Throughout, we impose the following assumptions.
\begin{assumption}[Consistency] \label{asmp: consistency}
If $\T=\t$, then $Y=Y(\t)$.
\end{assumption}

\begin{assumption}[Unconfoundedness] \label{asmp: m uncon}
$\forall \t$, $Y(\t) \perp\!\!\!\perp \T \mid \X$.
\end{assumption}

\begin{assumption}[Reference-law support] \label{asmp: rlaw support}
For every block $S\subseteq[k]$, $g_S(\t_S\mid \x)>0$ for a.e. $(\t_S,\x)$ of interest. Moreover, for a.e. $\u_{-S}$,
\[
r_S(\u_{-S}\mid \t_S,\x)>0
\ \Longrightarrow\
g(\t_S,\u_{-S}\mid \x)>0.
\]
\end{assumption}

\begin{assumption}[Error Rate Assumptions] \label{asmp: rate}
    Suppose
    \begin{enumerate}[label=\textbf{\arabic*}, ref=4.\arabic*, leftmargin=10pt]
    \item (Cross-fitting) \label{asmp: cross fit}
        On each evaluation fold, the nuisance estimators
        $\widehat{\bar\mu}_A$ and $\widehat g_A$ are trained on observations outsie that fold.
        
        \item (Block positivity) \label{asmp: Block positivity}
        For every nonempty $A \in\operatorname{cl}(\mathcal F)$, there exist constants
        $c_A,c_A'>0$ such that $  g_A(\t_A\mid \x)\ge c_A$ and $\widehat g_A(\t_A\mid \x)\ge c_A'$ for a.e. $\x$ and a.e. $\u_A$ in the kernel neighborhoods of $\supp(Q_A)$.
        % almost everywhere.
        
        \item (Kernel and moment regularity) \label{asmp: Kernel condition}
        % For every nonempty $A\in\operatorname{cl}(\mathcal F)$,
        % $K_A$ is integrable and compactly supported, with $\|K_{A,h}\|_{L_1}=\|K_A\|_{L_1}<\infty$. 
        For every nonempty $A\in \operatorname{cl}(\mathcal F)$, $K_A\in L_1\cap L_2$ and is compactly supported with $\|K_{A,h}\|_{L_1}=\|K_A\|_{L_1}<\infty$.. Moreover, $\E[Y^2]<\infty$.
        
        \item (Evaluation law) \label{asmp: Evaluation law}
        Assume that for every $A \in \operatorname{cl}(\mathcal F)$, $Q_A$ has a bounded density $q_A$.
        
        \item (Nuisance rates) \label{asmp: Nuisance rates}
        For every nonempty $A \in\operatorname{cl}(\mathcal F)$, there exist sequences
        $a_{A,n},b_{A,n}\to0$ such that
        \begin{equation}
        \|\widehat{\bar\mu}_A-\bar\mu_A\|_{L_4(P_X\times\lambda_A)}
        =
        O_p(a_{A,n}),
        \end{equation}
        \begin{equation}
        \|\widehat g_A-g_A\|_{L_4(P_X\times\lambda_A)}
        =
        O_p(b_{A,n}),
        \end{equation}
        where $\lambda_A$ is Lebesgue measure restricted to a bounded region containing the kernel neighborhoods of $\operatorname{supp}(Q_A)$.
        
        \item (Second-stage rate) \label{asmp: Second rate}
        For every $A \in \mathcal F$, the second-stage learner satisfies
        \begin{equation}
        \|\widehat\phi_{A,h,g}-\widetilde \phi_{A,h,g}\|_{L_2(P_X\times Q_A)}
        =
        O_p(r_{A,n,h}).
        \end{equation}

    \end{enumerate}
\end{assumption}

Our theories are restated as follows.

\begin{proposition}[Identification of reference-law projected surfaces]
\label{prop:reference_law_identification}
Fix $S\subseteq [k]$.
Under Assumptions~\ref{asmp: consistency}, \ref{asmp: m uncon}, and
\ref{asmp: rlaw support}, for a.e. $(\t_S, \x)$ of interest,
\begin{equation}
\eta_{S,r}(\t_S,\x)
=
\int
\mu(\t_S,\u_{-S},\x)
\,r_S(\u_{-S}\mid \t_S,\x)\,
d\u_{-S}.
\end{equation}
\end{proposition}

\begin{proposition}[Reference-law-specific reconstruction]
\label{prop:global_reconstruction}
Fix any collection of reference laws $r$. Then the smoothed global target satisfies
\begin{equation}
\Phi_h(\t,\x)
=
\eta_{[k],h,r}(\t,\x)
=
\sum_{A \subseteq [k]}\phi_{A,h,r}(\t_A,\x).
\end{equation}
\end{proposition}

\begin{corollary}[Identification under block-level overlap]
\label{corol: identification}
    Let the retained block family be $\mathcal F$ and suppose Assumptions~\ref{asmp: consistency} and \ref{asmp: m uncon} hold.
    If block-level overlap holds a.e., i.e., $\forall S\in \operatorname{cl}(\mathcal F), g_S(\t_S\mid \x)>0$ for a.e. $(\t_S,\x)$ of interest, then $\Phi_h^{\mathcal F} (\t,\x)$ is identifiable a.e. Moreover, under exact block sparsity, i.e., $\phi_{A,h,g} =0$ a.e. for every $A \notin \mathcal F$, we have $\Phi^{\mathcal F}_h(\t,\x) = \Phi_h(\t,\x)$, i.e., $\Phi_h(\t,\x)$ is identifiable a.e.
\end{corollary}

\begin{proposition}[EIFs and orthogonal signals] 
\label{prop: eif}
Assume $\E[Y^2]<\infty$, $K_S\in L_1\cap L_2$, and local overlap holds on the kernel neighborhood of $\t_S$.
For nonempty $S\subseteq[k]$, let
\begin{equation}
\begin{aligned}
\Gamma^{\eta}_{S,h,g}(O;\t_S) := & \frac{ K_{S,h}(\T_S-\t_S) }{ g_S(\T_S\mid \X) } \{Y-\bar\mu_S(\T_S,\X)\}
\\&  + \eta_{S,h,g}(\t_S,\X).
\end{aligned}
\end{equation}
Then, $
\varphi_{S,h,g}^{\eta} (O;\t_S) = \Gamma^{\eta}_{S,h,g}(O;\t_S) - \Psi_{S,h,g}(\t_S)
$ is the EIF of $\Psi_{S,h,g}(\t_S)$ 
and 
$ \E\!\left[\Gamma^{\eta}_{S,h,g}(O;\t_S)\mid \X=\x\right] = \eta_{S,h,g}(\t_S,\x)$.

For the component surfaces, for the empty component, define 
$ \Gamma^{\phi}_{\emptyset,h,g}(O):=\Gamma^{\eta}_{\emptyset,h,g}(O)=Y$, 
and for the nonempty component $A \subseteq [k]$, recursively define
\begin{equation}
\begin{aligned}
 \Gamma^{\phi}_{A,h,g}(O;\t_A)
:= \Gamma^{\eta}_{A,h,g}(O;\t_A) - \sum_{B\subsetneq A}\Gamma^{\phi}_{B,h,g}(O;\t_B).
\end{aligned}
\end{equation}
Then $\varphi^{\phi}_{A,h,g}(O;\t_A) = \Gamma^{\phi}_{A,h,g}(O;\t_A)-\Theta_{A,h,g}(\t_A)$
is the EIF for \(\Theta_{A,h,g}(\t_A)\), 
and  $ \E\!\left[\Gamma^{\phi}_{A,h,g}(O;\t_A)\mid \X=\x\right] = \phi_{A,h,g}(\t_A,\x)$.
\end{proposition}

\begin{theorem} [Functional $L_2$ error bounds] \label{theo: rate}
    Suppose Assumption~\ref{asmp: rate} holds. Then, we have, for every $A \in \mathcal F$ 
    \begin{equation}
        \|\widehat\phi_{A,h,g}-\phi_{A,h,g}\|_{L_2(P_X\times Q_A)}
        = O_p\left(
             r_{A,n,h}  + \Delta_{A,n}
        \right),
    \end{equation}
    which further implies
    \begin{equation}
        \|\widehat\Phi_h^{\mathcal F}-\Phi_h^{\mathcal F}\|_{L_2(P_X\times Q)}
        = O_p\left(  \sum_{A\in \mathcal  F}r_{A,n,h}  + \sum_{A\in \mathcal F} \Delta_{A,n}
        \right).
    \end{equation}
    Moreover, if for some $\beta, C>0$, $\|\Phi_h-\Phi\|_{L_2(P_X\times Q)} \le C h^\beta$,
    then we have
    \begin{equation}
    \begin{aligned}
        & \|\widehat\Phi_h^{\mathcal F}-\Phi  \|_{L_2(P_X\times Q)}
        =  O_p\left(  \sum_{A\in \mathcal F} r_{A,n,h} + \sum_{A\in  F}\Delta_{A,n} \right) +  B_{\mathcal F,h} +  O \left(  h^\beta \right).        
    \end{aligned}
    \end{equation}
\end{theorem}

\section{Proof of Proposition \ref{prop:reference_law_identification}}

\begin{proof}
Fix any $(\t_S,\x)$ in the full-measure set specified by
Assumption~\ref{asmp: rlaw support}.
By definition,
\begin{equation}
\eta_{S,r}(\t_S,\x)
=
\int
\Phi\bigl( (\t_S,\u_{-S}),\x \bigr)\,r_S(\u_{-S}\mid \t_S,\x)\,d\u_{-S},
\end{equation}
By Assumption~\ref{asmp: rlaw support}, the reference law places mass only on
values of $\u_{-S}$ that are supported by the observed treatment assignment
mechanism conditional on $(\T_S,\X)=(\t_S,\x)$. Hence, for
$r(\cdot\mid\t_S,\x)$-a.e. $\u_{-S}$, consistency and
unconfoundedness imply
\begin{equation}
\Phi((\t_S,\u_{-S}),\x)
=
\mathbb E[
Y\mid
\T_S=\t_S,\T_{-S}=\u_{-S},\X=\x
]
=
\mu(\t_S,\u_{-S},\x).
\end{equation}
Substituting this equality into the defining integral finishes our proof.
\end{proof}

\section{Proof of Proposition \ref{prop:global_reconstruction}}
\begin{proof}
By the recursive definition
\begin{equation} 
\eta_{A,h,r}(\t_A,\x)
=
\sum_{B \subseteq A}\phi_{B,h,r}(\t_B,\x),
\end{equation}
taking $A = [k]$, we directly have 
\begin{equation}
\eta_{[k],h,r}(\t_A,\x)
=
\sum_{B \subseteq [k]}\phi_{B,h,r}(\t_B,\x).
\end{equation}
Then, since the full block has no complement coordinates, thus $\Phi_h(\t,\x)
=
\eta_{[k],h,r}(\t,\x)
=
\sum_{A \subseteq [k]}\phi_{A,h,r}(\t_A,\x)$ holds, which finishes our proof.
\end{proof}

\section{Proof of Corollary \ref{corol: identification}}

\begin{proof}
Under the natural reference law, for every
$S\in\operatorname{cl}(\mathcal F)$ and for a.e. $(\t_S,\x)$ of
interest,
\begin{equation}
\begin{aligned}
 \eta_{S,g}(\t_S,\x) 
 =&  \int \mu(\t_S,\u_{-S},\x) f_{\T_{-S}\mid\T_S,\X}(\u_{-S}\mid \t_S,\x) \,d\u_{-S}
\\ =& \bar\mu_S(\t_S,\x).
\end{aligned}
\end{equation}
Then, $\eta_{S,h,g}=
\int
K_{S,h}(\u_S-\t_S)\,\bar{\mu}_S(\u_S,\x)\,d\u_S$ is identifiable a.e. under block-level overlap condition.
By the recursive definition, each $\phi_{A,h,g}$ with $A\in\mathcal F$ is identified a.e. from the projected surfaces indexed by $S\subseteq A$, all of which belong to $\operatorname{cl}(\mathcal F)$.
Therefore, $\Phi_h^{\mathcal F}=\sum_{A\in\mathcal F}\phi_{A,h,g}$ is identified a.e. 
Under exact block sparsity, $\phi_{A,h,g} =0$ a.e for every $ A\notin \mathcal F$, thus we have
\begin{equation}
\begin{aligned}
    \Phi_h(\t,\x)
     = \sum_{A\subseteq [k]}\phi_{A,h,g}(\t_A,\x)
     = \sum_{A \in {\mathcal F} }\phi_{A,h,g}(\t_A,\x)
     = \Phi_h^{\mathcal F}(\t,\x)
\end{aligned}
\end{equation}
a.e. and thus $\Phi_h(\t,\x)$ is also identified a.e.

\end{proof}

\section{Proof of Proposition \ref{prop: eif}}

\begin{proof}
Under the stated kernel, moment, and local positivity conditions,
the candidate influence function belongs to $L_2^0(P)$.

\textbf{EIF of $\Psi_{S,h,g}(\t_S)$ and signal property.}

By the reduced-form representation,
\begin{equation}
\Psi_{S,h,g}(\t_S)  = \bE[\eta_{S,h,g}(\t_S,\X)],
\qquad
\eta_{S,h,g}(\t_S,\x) = \int K_{S,h}(\u_S-\t_S)\,\bar{\mu}_S(\u_S,\x)\,d\u_S.
\end{equation}

For the signal property,
\begin{equation}
\begin{aligned}
&\E\!\left[
 \frac{ K_{S,h}(\T_S-\t_S) }{ g_S(\T_S\mid \X) } \{Y-\bar\mu_S(\T_S,\X)\} 
\;\middle|\; \X=\x
\right] \\
&=
\E \left[
\frac{ K_{S,h}(\T_S-\t_S) }{ g_S(\T_S\mid \X) }
\underbrace{\E[Y-\bar\mu_S(\T_S,\X)\mid \T_S,\X]}_{=\,0}
\;\middle|\; \X=\x \right] \\
&=0,
\end{aligned}
\end{equation}
where the first equality holds due to the iterated expectation law.
Hence
\begin{equation}
\E\!\left[\Gamma_{S,h,g} ^\eta (O;\t_S )\mid \X=\x\right]
=
\eta_{S,h,g}(\t_S,\x).
\end{equation}

Now let \(P_\varepsilon\) be a regular parametric submodel with score $\ell(O)$. 
Although the subscript $g$ records the natural reference law, the reduced-form functional depends on $P$ through $\bar\mu_S$ and the marginal law $P_\X$.
Thus we have
% Since the natural-law functional depends on the observed law only through \(\bar\mu_S\), \(g_S\), and the marginal law of \(\X\), we have
\begin{equation}
\left.\frac{d}{d\varepsilon}\Psi_{S,h,g}(P_\varepsilon;\t_S)\right|_{\varepsilon=0}
=
\E\!\left[\{ \eta_{S,h,g}(\t_S,\X) - \Psi_{S,h,g}(\t_S)\}\ell(O)\right]
+
\int\int
K_{S,h}(\u_S-\t_S) \dot{\bar\mu}_S(\u_S,\x) \,d\u_S\,dP_\X(\x),
\end{equation}
where
\begin{equation}
\dot{\bar\mu}_S(\u_S,\x) :=
\left. \frac{d}{d\varepsilon}
\bar\mu_{S,\varepsilon}(\u_S,\x)
\right|_{\varepsilon=0}.
\end{equation}

Since
\begin{equation}
\dot{\bar\mu}_S(\u_S,\x)
=
\bE\!\left[
\{
Y-\bar\mu_S(\u_S,\x)
\}
\ell(O)
\mid
\T_S=\u_S,\X=\x
\right],
\end{equation}
we have 
\begin{equation}
\int\int
K_{S,h}(\u_S-\t_S)
\dot{\bar\mu}_S(\u_S,\x)
\,d\u_S\,dP_\X(\x)
\nonumber
=
\bE\!\left[
\frac{K_{S,h}(\T_S-\t_S)}
     {g_S(\T_S\mid\X)}
\{
Y-\bar\mu_S(\T_S,\X)
\}
\ell(O)
\right].
\end{equation}

Therefore, combining above equations, we have
\begin{equation}
\left.\frac{d}{d\varepsilon}\Psi_{S,h,g}(P_\varepsilon;\t_S)\right|_{\varepsilon=0}
=
\E\!\left[ \varphi_{S,h,g} ^\eta (O;\t_S)\,\ell(O)\right],
\end{equation}
which finishes the first result.

\textbf{EIF of $\Theta_{A,h,g}(\t_A)$ and signal property.}

For the block component signal, note that for the empty block,
\begin{equation}
\E[\Gamma^\phi_{\emptyset,h,g}(O)\mid \X=\x]=\E[Y\mid X=x]=\phi_{\emptyset,h,g}(\x).
\end{equation}
Moreover,
\begin{equation}
\Theta_{\emptyset,h,g}=\bE[Y],
\qquad
\varphi^\phi_{\emptyset,h,g}(O)
=
Y-\bE[Y].
\end{equation}

For any nonempty $A \subseteq [k]$, by the recursive definition and the result above,
\begin{equation}
\begin{aligned}
\E[\Gamma^\phi_{A ,h,g}(O;\t_A)\mid \X=\x]
& =
\E[\Gamma^\eta_{A ,h,g}(O;\t_A)\mid \X=\x]
-
\sum_{B\subsetneq A}\E[\Gamma^\phi_{B,h,g}(O;\t_B)\mid \X=\x]
\\& =
\eta_{A,h,g}(\t_A,\x)-\sum_{B\subsetneq A}\phi_{B,h,g}(\t_B,\x)
\\& =
\phi_{A,h,g}(\t_A,\x).
\end{aligned}
\end{equation}
Hence $\Gamma^\phi_{A,h,g}(O;\t_A)$ is a signal for the conditional component surface.

Further, the component blocks satisfy
\begin{equation}
\Theta_{A,h,g}(\t_A)
=
\Psi_{A,h,g}(\t_A)
-
\sum_{B\subsetneq A}
\Theta_{B,h,g}(\t_B).
\end{equation}
By linearity of pathwise derivatives and induction,
\begin{equation}
\begin{aligned}
\varphi^\phi_{A,h,g}(O;\t_A)
&=
\varphi^\eta_{A,h,g}(O;\t_A)
-
\sum_{B\subsetneq A}
\varphi^\phi_{B,h,g}(O;\t_B)
\\ &=
\Gamma^\eta_{A,h,g}(O;\t_A)
-
\Psi_{A,h,g}(\t_A) 
-
\sum_{B\subsetneq A}
\left\{
\Gamma^\phi_{B,h,g}(O;\t_B)
-
\Theta_{B,h,g}(\t_B)
\right\}
\\ &=
\Gamma^\eta_{A,h,g}(O;\t_A)
-\sum_{B\subsetneq A} \Gamma^\phi_{B,h,g}(O;\t_B)
-
\left( \Psi_{A,h,g}(\t_A) 
-
\sum_{B\subsetneq A} \Theta_{B,h,g}(\t_B)
\right) 
\\ &=
\Gamma^\phi_{A,h,g}(O;\t_A)
-
\Theta_{A,h,g}(\t_A).
\end{aligned}
\end{equation}
Thus $\varphi^\phi_{A,h,g}(O;\t_A)$ is the EIF of
$\Theta_{A,h,g}(\t_A)$, which finishes our proof.

\end{proof}

\section{Proof of Theorem \ref{theo: rate}}

\begin{proof}
By cross-fitting, we condition on the training sample of a generic evaluation fold, treat the fitted nuisances as fixed, and suppress the fold index for notational simplicity.

    Define
    \begin{equation}
        \Delta_{\mu,A}(\t_A,\x) = \widehat{\bar\mu}_A(\t_A,\x)-\bar\mu_A(\t_A,\x), \qquad
        \Delta_{g,A}(\t_A,\x)=\widehat g_A(\t_A\mid x)-g_A(\t_A\mid x).
    \end{equation}
    Let $\widehat G^\eta_{A,h,g}(\t_A,\x)=\mathbb E[ \widehat\Gamma^\eta_{A,h,g}(O;\t_A) \mid \widehat\eta,\widehat g,\X=\x ]$ and by the definition of $\widehat\Gamma^\eta_{A,h,g}$,
    we have 
    \begin{equation}
        \widehat G^\eta_{A,h,g}(\t_A,\x)
        =\widehat\eta_{A,h,g}(\t_A,\x) + \mathbb E\left[ \frac{K_{A,h}(\T_A-\t_A)} {\widehat g_A(\T_A\mid X)} \{Y-\widehat{\bar\mu}_A(\T_A,X)\} \mid \widehat\eta,\widehat g,\X=\x \right].
    \end{equation}
    Under Assumption \ref{asmp: cross fit}, conditional on the nuisance estimates, the evaluation observation is distributed according to the true law. 
    Since $\mathbb E[Y\mid \T_A=\t_A,\X=\x]=\bar\mu_A(\t_A,\x)$, the second term can be written as 
    \begin{equation}
        \int K_{A,h}(\u_A-\t_A) \frac{\bar\mu_A(\u_A,\x)-\widehat{\bar\mu}_A(\u_A,\x)} {\widehat g_A(\u_A\mid \x)} g_A(\u_A\mid \x)\,d\u_A.
    \end{equation}
    Thus, 
    \begin{equation}
        \widehat G^\eta_{A,h,g}(\t_A,\x)
        =\int K_{A,h}(\u_A-\t_A)\widehat{\bar\mu}_A(\u_A,\x)\,d\u_A
         +\int K_{A,h}(\u_A-\t_A) \frac{\bar\mu_A(\u_A,\x)-\widehat{\bar\mu}_A(\u_A,\x)} {\widehat g_A(\u_A\mid \x)} g_A(\u_A\mid \x)\,d\u_A.
    \end{equation}
    Based on the definition $\eta_{A,h,g}(\t_A,\x)=\int K_{A,h}(\u_A-\t_A)\bar\mu_A(\u_A,\x)\,d\u_A$, we have
        \begin{equation}
        \widehat G^\eta_{A,h,g}(\t_A,\x) - \eta_{A,h,g}(\t_A,\x)
        = \int K_{A,h}(\u_A-\t_A) \Delta_{\mu,A}(\u_A,\x) \frac{\Delta_{g,A}(\u_A,\x)} {\widehat g_A(\u_A\mid x)} d\u_A.
    \end{equation}
    Define $R_A(\t_A,\x) = \Delta_{\mu,A}(\t_A,\x) \frac{\Delta_{g,A}(\t_A,\x)}
{\widehat g_A(t_A\mid \x)}$, we obtain 
    $\widehat G^\eta_{A,h,g}-\eta_{A,h,g} = K_{A,h} *_A R_A,$
    where the convolution is only over the coordinates in $A$.
    Under Assumption \ref{asmp: Evaluation law}, the boundedness of density of $Q_A$, and Young's inequality, we have
    \begin{equation}
        \|\widehat G^\eta_{A,h,g}-\eta_{A,h,g}\|_{L_2(P_X\times Q_A)}
            \lesssim \|K_{A,h}\|_{L_1}\|R_A\|_{L_2(P_X\times\lambda_A)}.
    \end{equation}  
    Under Assumption \ref{asmp: Kernel condition}, $\|K_{A,h}\|_{L_1}=\|K_A\|_{L_1}$,
    and Assumption \ref{asmp: Block positivity},
    we have 
    \begin{equation}
        \|R_A\|_{L_2(P_X\times\lambda_A)} 
          \le  (c_A')^{-1} \|\Delta_{\mu,A}\Delta_{g,A}\|_{L_2(P_X\times\lambda_A)}.
    \end{equation}
    Using Holder's inqeuality, we obtain
    \begin{equation}
        \|\Delta_{\mu,A}\Delta_{g,A}\|_{L_2}
            \le \|\Delta_{\mu,A}\|_{L_4} \|\Delta_{g,A}\|_{L_4}.
    \end{equation}
    Hence, under Assumption \ref{asmp: Nuisance rates}, we have
    \begin{equation}
    \|\widehat G^\eta_{A,h,g}-\eta_{A,h,g}\|_{L_2(P_X\times Q_A)}
      = O_p(a_{A,n}b_{A,n}).
    \end{equation}

    Next, define
     \begin{equation}   
        \zeta_A := \widehat G^\eta_{A,h,g}-\eta_{A,h,g},
        \qquad
        \delta_A := \widehat G^\phi_{A,h,g}-\phi_{A,h,g}.
    \end{equation}
    For the empty block, $\widehat\Gamma^\phi_{\emptyset,h,g}(O)=Y$, thus
    $\widehat G^\phi_{\emptyset,h,g}(x) = \mathbb E[Y\mid X=x] = \phi_{\emptyset,h,g}(x)$, implying $\delta_{\emptyset}=0$.
    For the nonempty block, by the recursive definitions, we have
    \begin{equation}   
        \widehat G^\phi_{A,h,g} = \widehat G^\eta_{A,h,g} - \sum_{B\subsetneq A}\widehat G^\phi_{B,h,g},
        \qquad
        \phi_{A,h,g} = \eta_{A,h,g} - \sum_{B\subsetneq A}\phi_{B,h,g}.
    \end{equation}
    Thus, we have
    \begin{equation}   
        \delta_A = \zeta_A - \sum_{B\subsetneq A}\delta_B.
    \end{equation}
    Since $\mathrm{cl}(F)$ is downward closed, Mobius inversion on the subset lattice gives
    \begin{equation}
        \delta_A = \sum_{B\subseteq A} (-1)^{|A|-|B|}\zeta_B
                =\sum_{\emptyset\neq B\subseteq A} (-1)^{|A|-|B|}\zeta_B,
    \end{equation}
    where the second equality hold since $\delta_{\emptyset}=\zeta_{\emptyset}=0$.
    Taking norms and using the trangle inequality, we have
    \begin{equation}
        \|\delta_A\|_{L_2(P_X\times Q_A)} 
        \le \sum_{\emptyset\neq B\subseteq A} \|\zeta_B(\t_B,\x)\|_{L_2(P_X\times Q_A)}.
    \end{equation}
    Note $ B\subseteq A $, thus $Q_B$ is the marginal of $Q_A$ on the coordinates in $B$, implying that 
    \begin{equation}
    \|\zeta_B(\t_B,\x)\|_{L_2(P_X\times Q_A)}
        = \|\zeta_B(\t_B,\x)\|_{L_2(P_X\times Q_B)}.
    \end{equation}
    Therefore, we have
    \begin{equation} \label{appeq: rate G phi}
    \|\widehat G^\phi_{A,h,g}-\phi_{A,h,g}\|_{L_2(P_X\times Q_A)}
        = O_p\left( \sum_{\emptyset\neq B\subseteq A} a_{B,n}b_{B,n} \right).
    \end{equation}

    For each block $A \in \mathcal F$, the trangle inequality implies 
    \begin{equation}
        \|\widehat\phi_{A,h,g}-\phi_{A,h,g}\|_{L_2(P_X\times Q_A)}
            \le \|\widehat\phi_{A,h,g}-\widehat G^\phi_{A,h,g}\|_{L_2(P_X\times Q_A)}
                + \|\widehat G^\phi_{A,h,g}-\phi_{A,h,g}\|_{L_2(P_X\times Q_A)}.
    \end{equation}  
    Under Assumption \ref{asmp: Second rate}, $\|\widehat\phi_{A,h,g}-\widehat G^\phi_{A,h,g}\|_{L_2(P_X\times Q_A)}  = O_p(r_{A,n,h})$, and using Eq. \ref{appeq: rate G phi}, we have
    \begin{equation}
        \|\widehat\phi_{A,h,g}-\phi_{A,h,g}\|_{L_2(P_X\times Q_A)}
            =O_p \left(r_{A,n,h} + \sum_{\emptyset\neq B\subseteq A} a_{B,n}b_{B,n}  \right).
    \end{equation} 

    Finally, again using the trangle inequality and $Q_A$ is the marginal of Q, we have
    \begin{equation}
        \|\widehat\Phi_h^F-\Phi_h^F\|_{L_2(P_X\times Q)} 
        \le \sum_{A\in \mathcal F} \|\widehat\phi_{A,h,g}-\phi_{A,h,g}\|_{L_2(P_X\times Q_A)}
    \end{equation}
    implying that
    \begin{equation}
        \| \widehat\Phi_h^F -\Phi_h^F  \|_{L_2(P_X\times Q)} 
        = O_p\left( \sum_{A\in \mathcal F}r_{A,n,h} + \sum_{A\in \mathcal F}\sum_{\emptyset\neq B\subseteq A} a_{B,n}b_{B,n} \right).
    \end{equation}

    Moreover, $  \|\widehat\Phi_h^F-\Phi\|_{L_2(P_X\times Q)} $ can be written as
    \begin{equation}
        \|\widehat\Phi_h^F-\Phi\|_{L_2(P_X\times Q)} 
        \le \|\widehat\Phi_h^F-\Phi_h^F\|_{L_2(P_X\times Q)} +
            \|\Phi_h^F-\Phi_h\|_{L_2(P_X\times Q)} +
            \|\Phi_h-\Phi\|_{L_2(P_X\times Q)}
    \end{equation}
    which finishes our proof.
\end{proof}

\section{Algorithm Details}

\begin{algorithm}[!h]
\caption{Grid-stacked orthogonal estimation of the global surface}
\label{alg:grid_structured_estimation}
\begin{algorithmic}[1]
\State \textbf{Input:}
Active block family $\mathcal F$, bandwidth $h$,
its closure $\operatorname{cl}(\mathcal F)$,
projection-compatible grids
$\{\mathcal G_A:A\in\operatorname{cl}(\mathcal F),
A\neq\emptyset\}$,
and a common cross-fitting partition.

\For{each nonempty projected block
$S\in\operatorname{cl}(\mathcal F)$}
    \State Cross-fit
    $\widehat{\bar\mu}_S(\t_S,\x)$ and
    $\widehat g_S(\t_S\mid\x)$ using the common partition.
    \For{each observation $i$ and each grid point
    $\t_{S,m}\in\mathcal G_S$}
        \State Construct the out-of-fold projected-surface signal
        $\widehat\Gamma^\eta_{S,h,g}(O_i;\t_{S,m})$.
    \EndFor
\EndFor

\State Set
$\widehat\Gamma^\phi_{\emptyset,h,g}
(O_i;\t_{\emptyset}) := Y_i$
for all $i=1,\ldots,n$, where $\t_{\emptyset}$ is the empty tuple.

\For{each nonempty component block
$A\in\operatorname{cl}(\mathcal F)$
in increasing order of $|A|$}
    \For{each observation $i$ and each grid point
    $\t_{A,m}\in\mathcal G_A$}
        \State Compute
        \[
        \widehat\Gamma^\phi_{A,h,g}(O_i;\t_{A,m})
        :=
        \widehat\Gamma^\eta_{A,h,g}(O_i;\t_{A,m})
        -
        \sum_{B\subsetneq A}
        \widehat\Gamma^\phi_{B,h,g}
        \bigl(O_i;(\t_{A,m})_B\bigr).
        \]
    \EndFor
\EndFor

\State Fit $\widehat\phi_{\emptyset,h,g}(\x)$
by regressing $Y_i$ on $\X_i$.

\For{each nonempty active component $A\in\mathcal F$}
    \State Form the stacked dataset
    \[
    \mathcal D_A
    :=
    \left\{
    \left(
    (\t_{A,m},\X_i),
    \widehat\Gamma^\phi_{A,h,g}(O_i;\t_{A,m})
    \right):
    i=1,\ldots,n,\;
    m=1,\ldots,M_A
    \right\}.
    \]
    \State Fit a surface learner on $\mathcal D_A$ to obtain
    $\widehat\phi_{A,h,g}(\t_A,\x)$.
\EndFor

\State Reconstruct the global smoothed surface:
\[
\widehat\Phi_h^{\,\mathcal F}(\t,\x)
=
\sum_{A\in\mathcal F}
\widehat\phi_{A,h,g}(\t_A,\x).
\]

\State \textbf{Output:}
$\widehat\Phi_h^{\,\mathcal F}(\t,\x)$.
\end{algorithmic}
\end{algorithm}

We provide our estimator details in Algorithm~\ref{alg:grid_structured_estimation}.

\section{Additional Experimental Details and Results}

\subsection{Datasets}

\subsubsection{Datasets} 
Since true HDRS is not available in real-world applications, in line with previous work~\cite{schweisthal2023reliable,zhu2024contrastive,zhu2025learning}, we evaluate our method using both synthetic datasets and semi-synthetic datasets including IHDP~\cite{hill2011bayesian}, NEWS~\cite{pmlr-v48-johansson16}, and MIMIC-IV~\cite{johnson2023mimic}. 

Specifically, for synthetic datasets, we construct a limited-overlap design in which the full treatment vector is not globally supported, while every active low-dimensional block remains locally positive. Both experiment families use the same three bounded covariate roles
$\bz=(z_1,z_2,z_3)\in[-1,1]^3$ and the same treatment and outcome
mechanisms. For the controlled synthetic experiments, we draw
$\x\sim\mathrm{Unif}([-1,1]^{10})$ and set
$\bz=(x_1,x_2,x_3)$. For $j<k$, define
\begin{equation}
u_j(\bz)=\frac{z_1+(-1)^j z_2}{2},\qquad
p_j(\bz;\rho)=\frac{1}{2}+\frac{\rho}{2}u_j(\bz),
\end{equation}
and independently draw $S_j\in\{-1,1\}$ with
$\Pr(S_j=1\mid\bz)=p_j(\bz;\rho)$. The final sign and continuous
treatments are
\begin{equation}
\begin{aligned}
S_k&=\{2\,\mathbb{I}(z_3\geq0)-1\}\prod_{j<k}S_j,
T_j=\frac{1}{2}+S_jR_j,\qquad
R_j\stackrel{\mathrm{iid}}{\sim}\mathrm{Unif}(0,1/2).
\end{aligned}
\end{equation}
For every $\bz$, the parity constraint assigns zero density to exactly
half of the full-dimensional sign cells. In contrast, every singleton
and pair density is positive and is bounded below by $(1-\rho)^2$.
Thus, global overlap fails while the block-level positivity required by
our estimator holds.

Outcomes follow $Y=\Phi(\t,\bz)+\epsilon$, where
$\epsilon\sim N(0,0.5^2)$ and
\begin{equation}
\begin{aligned}
\Phi(\t,\bz)={}m(\bz)+\frac{1}{\sqrt{k}}\sum_{j=1}^k b_j(\bz)h(t_j)
+\frac{\alpha_{\mathrm{adj}}}{\sqrt{k-1}}
\sum_{j=1}^{k-1}c_j(\bz)h(t_j)h(t_{j+1})
+\frac{\alpha_{\mathrm{nonadj}}}{\sqrt{|\mathcal P|}}
\sum_{(j,\ell)\in\mathcal P}d_{j\ell}(\bz)h(t_j)h(t_\ell),
\end{aligned}
\end{equation}
with $h(t)=\sqrt{2}\cos(2\pi t)$ and $\mathcal P=\{(j,\ell):\ell-j>1\}$. We use
\begin{align*}
m(\bz)&=0.5z_1+0.25(z_2^2-1/3)+0.25\sin(\pi z_3),
b_j(\bz)=1+0.25u_j(\bz)\quad(j<k),\\
b_k(\bz)&=1+0.25z_3,
c_j(\bz)=1+0.125\{z_1+(-1)^jz_2\},
d_{j\ell}(\bz)=1+0.10\{z_1+(-1)^{j+\ell}z_2\}.
\end{align*}
The $k$-dependent normalizations keep the signal scale comparable across treatment dimensions. Moreover, $h$ integrates to zero separately on $[0,1/2]$ and $[1/2,1]$, preventing projection leakage among the declared main, adjacent-pair, and nonadjacent-pair blocks.

For semi-synthetic datasets, we reuse the covariates from IHDP, NEWS, and MIMIC-IV.
Specifically, IHDP contributes $28$ features, NEWS contributes $498$
features, and MIMIC-IV contributes $27$ features. For each dataset and seed,
we deterministically shuffle the individuals, hold out $256$ for testing,
and use all remaining individuals for training, giving train sizes $491$, $2737$, and $5024$, respectively. We partition their covariates evenly into three disjoint groups, and transform the covariates of the three groups into new covariates $(z_1, z_2, z_3) \in [-1,1]^3$. 
All transformations are fitted on the training split only. Each raw feature is min--max scaled to $[-1,1]$ (constant columns are set to zero), and test values outside the training range are clipped. 
In the original column order, the features are partitioned as evenly as possible into three disjoint groups. 
Let $q_r$ be the row mean within group $r$ and $\widehat F_r$ the training empirical mid-rank CDF of $q_r$. 
We set $z_r=2\widehat F_r(q_r)-1$; test roles use interpolation in the corresponding training CDF and are clipped to $[-1,1]$. 
Every method receives the same covariate vector $\x=(z_1,z_2,z_3,\widetilde\x_{\mathrm{raw}})$, of dimension $31$ for IHDP, $501$ for NEWS, and $30$ for MIMIC-IV. 
Treatment and outcome are then generated by the common equations above, so the semi-synthetic study
preserves the same half-volume full-dimensional support hole and the same active-block positivity lower bound.

Unless speicified, the default setting is treatment dimension $k=5$, sample size $n=1000$, overlap strength $\rho=0.7$, and $(\alpha_{\mathrm{adj}},\alpha_{\mathrm{nonadj}})=(1,0)$. We vary $k\in\{3,4,5,10,20\}$, $\rho\in\{0,0.4,0.7,0.85,0.9\}$, $n\in\{500,1000,2000,4000,5000\}$. 

\subsection{Implementation Details}

Our code will be available upon acceptance.
We use histogram gradient boosting (HGB) for the outcome nuisance regression, an HGB-based Gaussian location–scale model for the conditional treatment density where HGB estimates the coordinate-wise conditional means and log-variances, and tensor-spline varying-coefficient models for second-stage blockwise surface estimation.
Across all experiments, the overall candidate pool was
$
h\in\{0.15,0.20,0.25,0.35\},
c\in\{0.5,1,2,4\},
K\in\{3,4\},
$
which corresponds to bandwidth, IPW clipping, and spline knot numbers.
For the sample-size experiments, we additionally varied the relative leaf fraction
$q\in\{0.01,0.02,0.04\}$ and used
$
L(n,q)=\max\{10,\operatorname{round}(qn)\}
$
for both the outcome learner and the propensity learner to flexibly handle the effect of varying sample size. The tuning seed is $101$ and formal results are obtained from $10$ different seeds $0$ to $9$. For baselines, we use their official code, specifically, ACFR~\cite{kazemi2024adversarially} in \url{https://github.com/amirrezakazemi/acfr},
GIKS~\cite{nagalapatti2024continuous} in \url{https://github.com/nlokeshiisc/GIKS_release}, 
CausalEGM~\cite{liu2024encoding} in \url{https://github.com/suwonglab/causalegm},
DCNet~\cite{schweisthal2023reliable} in \url{https://github.com/JSchweisthal/ReliableDosageCombi}, 
and both CRNet~\cite{zhu2024contrastive} and WDBN~\cite{zhu2025learning} in \url{https://github.com/euzmin/Contrastive-Balancing-Representation-Network-CRNet}.
Since ACFR, GIKS, and CausalEGM are designed for single continuous treatment, we adapt them to the multiple continuous treatment setting.
Under DCNet's default spline and network configuration, a direct full tensor-product extension of its prediction head contains $2601\times 5^k$ treatment-dependent coefficient parameters.
This amounts to approximately $25.4$ billion parameters for $k=10$ and $2.48\times10^{17}$ parameters for $k=20$.
Storing these coefficients alone in FP32 would require approximately $94.6$ GiB
and $881$ PiB, respectively.
In our implementation, we retain the original full tensor-product parameterization for $k\leq5$.
For computational feasiable, for $k\in\{10,20\}$, we replace the full coefficient tensor with a rank-64 canonical polyadic (CP) factorization.

CPU-based experiments were conducted on a dual-socket server equipped
with two Intel Xeon E5-2620 v4 processors at 2.10\,GHz
(16 physical cores and 32 logical CPUs in total), or on a Laptop
equipped with an Intel Core Ultra 7 255HX processor.
GPU-based experiments were conducted using a single NVIDIA GeForce RTX
2080 Ti GPU on a server equipped with three such GPUs, or using an
NVIDIA GeForce RTX 5060 Laptop GPU.

\subsection{Experimental Results with Varying Sample Size}

\begin{figure}[!h]
    \centering
    \includegraphics[width=.5\linewidth]{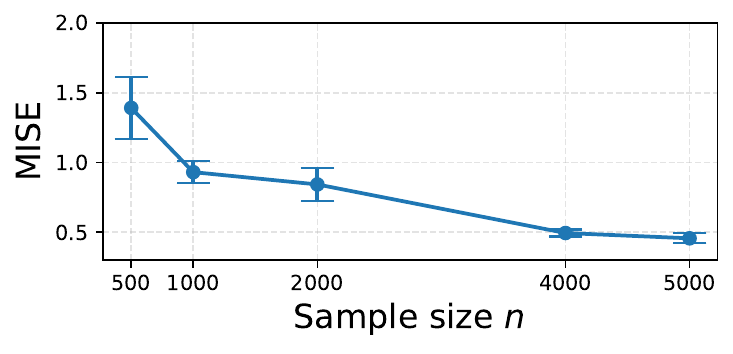}
    \caption{MISE under varying sample size.}
    \label{fig: sample size}
\end{figure}

\textbf{Effect of sample size.}
Fig.~\ref{fig: sample size} shows that MISE decreases steadily as the sample size increases, while the standard deviation also becomes smaller, indicating more accurate and stable estimation. 
The gains are most pronounced before approximately $n=4000$, after which the curve begins to plateau, suggesting diminishing returns from additional samples. 
This improvement is attributable to more reliable estimation of both the block-level nuisance functions and the second-stage orthogonal regression.

\subsection{Stress Test under Weak Overlap}
\label{sec:stress_overlap}

\textbf{Effect of weak overlap.}
We retain the original cosine outcome mechanism and covariate distribution, with $n=1000$ and $k=5$, but replace treatment assignment by
$f(\mathbf{t}\mid x)=\prod_{j=1}^{k}[1+\rho(0.9+0.1x_1)s(t_j)]$,
where $s(t)=1$ for $t\geq 1/2$ and $-1$ otherwise.
Increasing $\rho$ reduces coverage of the low-dose region while preserving full support for $\rho<1$.
Table~\ref{tab:stress_overlap} reports full-domain MISE over ten new training seeds.
ANOVA achieves lower mean MISE than all seven baselines at every tested overlap level.

\begin{table*}[t]
\centering
\resizebox{.9\textwidth}{!}{
\begin{tabular}{lcccccc}
\toprule
Method & $\rho=0$ & $\rho=0.4$ & $\rho=0.7$ & $\rho=0.9$ & $\rho=0.98$ & Overall \\
\midrule
S-Learner
& $1.868 \pm 0.190$ & $1.823 \pm 0.174$ & $1.847 \pm 0.143$
& $2.012 \pm 0.165$ & $2.282 \pm 0.230$ & $1.966 \pm 0.148$ \\
GIKS-Vec
& $3.235 \pm 0.195$ & $3.367 \pm 0.164$ & $3.951 \pm 0.200$
& $5.306 \pm 0.458$ & $7.022 \pm 0.706$ & $4.576 \pm 0.236$ \\
ACFR-Vec
& $1.690 \pm 0.231$ & $1.717 \pm 0.146$ & $1.846 \pm 0.127$
& $2.262 \pm 0.163$ & $2.702 \pm 0.192$ & $2.043 \pm 0.111$ \\
CausalEGM-Vec
& $1.292 \pm 0.213$ & $1.415 \pm 0.254$ & $1.746 \pm 0.364$
& $1.838 \pm 0.290$ & $1.992 \pm 0.324$ & $1.657 \pm 0.217$ \\
DCNet
& $1.515 \pm 0.124$ & $1.460 \pm 0.126$ & $1.581 \pm 0.121$
& $1.762 \pm 0.138$ & $1.964 \pm 0.161$ & $1.656 \pm 0.118$ \\
CRNet
& $1.349 \pm 0.120$ & $1.399 \pm 0.113$ & $1.559 \pm 0.143$
& $1.857 \pm 0.192$ & $2.059 \pm 0.176$ & $1.645 \pm 0.095$ \\
WDBN
& $1.352 \pm 0.157$ & $1.385 \pm 0.165$ & $1.579 \pm 0.183$
& $1.865 \pm 0.200$ & $2.084 \pm 0.272$ & $1.653 \pm 0.148$ \\
\midrule
Ours
& $0.736 \pm 0.069$ & $0.816 \pm 0.068$ & $1.056 \pm 0.103$
& $1.226 \pm 0.123$ & $1.455 \pm 0.167$ & $1.058 \pm 0.089$ \\
\bottomrule
\end{tabular}
}
\caption{Weak-overlap stress test.}\label{tab:stress_overlap}
\end{table*}

\subsection{Observed-Data Block-Family Selection}
\label{sec:selected}

Following Appendix J's heuristic, we select the simplest of main/adjacent/all-pairs within one SE of the lowest factual MSE on a 20\% holdout, then refit on full data. 
We extend the original experiments in Tables 1 and 2 of the main text. The additional results are shown in Table~\ref{tab:selected_structure} and Table~\ref{tab:selected_main}.
The results demonstrate that the proposed selection strategy is generally effective across different outcome mechanisms and treatment dimensionalities.

\begin{table}[t]
\centering
\resizebox{.6\linewidth}{!}{
\begin{tabular}{ccccc}
\toprule
$(\alpha_{\mathrm{adj}},\alpha_{\mathrm{nonadj}})$
& Main & Adjacent & All-pairs & Selected \\
\midrule
$(0,0)$
& $0.420 \pm 0.127$ & $0.395 \pm 0.086$
& $0.457 \pm 0.102$ & $0.367 \pm 0.095$ \\
$(1,0)$
& $1.463 \pm 0.096$ & $1.184 \pm 0.152$
& $1.101 \pm 0.211$ & $1.167 \pm 0.166$ \\
$(0,1)$
& $1.503 \pm 0.140$ & $1.473 \pm 0.132$
& $1.239 \pm 0.137$ & $1.351 \pm 0.155$ \\
$(1,1)$
& $2.744 \pm 0.182$ & $2.122 \pm 0.123$
& $2.116 \pm 0.257$ & $2.339 \pm 0.330$ \\
\bottomrule
\end{tabular}
}
\caption{Block-family selection under different structural conditions.}
\label{tab:selected_structure}
\end{table}

\begin{table*}[t]
\centering
\resizebox{\textwidth}{!}{
\begin{tabular}{lcccccccc}
\toprule
Method & $k=3$ & $k=4$ & $k=5$ & $k=10$ & $k=20$
& IHDP & NEWS & MIMIC-IV \\
\midrule
Original adjacent
& $0.601 \pm 0.094$ & $0.863 \pm 0.055$ & $1.184 \pm 0.152$
& $1.402 \pm 0.156$ & $1.909 \pm 0.297$
& $1.303 \pm 0.115$ & $1.554 \pm 0.087$ & $0.546 \pm 0.046$ \\
Selected
& $0.582 \pm 0.086$ & $0.863 \pm 0.055$ & $1.144 \pm 0.143$
& $1.479 \pm 0.290$ & $2.049 \pm 0.270$
& $1.350 \pm 0.183$ & $1.554 \pm 0.087$ & $0.546 \pm 0.046$ \\
\bottomrule
\end{tabular}
}
\caption{Original adjacent family versus observed-data selection on the main synthetic and semi-synthetic benchmarks.}
\label{tab:selected_main}
\end{table*}

\section{Additional Disscusion on Relation between DGP Interactions and Block Components}
\label{app:dgp-block-correspondence}

The interaction terms used to specify an outcome-generating function
need not coincide with the reference-law-specific M\"obius components.
The latter are induced jointly by the outcome surface and the treatment
assignment law. In particular, dependence among treatments may
redistribute a structural term across multiple block components.

For clarity, we first consider the unsmoothed natural-law decomposition.
Let $\phi_{A,g}$ denote the components recursively induced by
$\{\eta_{S,g}:S\subseteq[k]\}$:
\begin{equation}
\phi_{\emptyset,g}(\x)
:=
\eta_{\emptyset,g}(\x),
\qquad
\phi_{A,g}(\t_A,\x)
:=
\eta_{A,g}(\t_A,\x)
-
\sum_{B\subsetneq A}
\phi_{B,g}(\t_B,\x).
\end{equation}

\paragraph{A counterexample under dependent treatments.}
Consider $k=2$ and an outcome surface containing only a structural
main-effect term,
\begin{equation}
\Phi(\t,\x)=f_{\{1\}}(t_1,\x).
\end{equation}
Define
\begin{equation}
m_{\emptyset}(\x)
:=
\mathbb E[
f_{\{1\}}(T_1,\x)
\mid \X=\x
],
\end{equation}
and
\begin{equation}
m_{\{2\}}(t_2,\x)
:=
\mathbb E[
f_{\{1\}}(T_1,\x)
\mid T_2=t_2,\X=\x
].
\end{equation}
The natural-law projected surfaces are
\begin{equation}
\begin{aligned}
\eta_{\emptyset,g}(\x)
&=m_{\emptyset}(\x),\\
\eta_{\{1\},g}(t_1,\x)
&=f_{\{1\}}(t_1,\x),\\
\eta_{\{2\},g}(t_2,\x)
&=m_{\{2\}}(t_2,\x),\\
\eta_{\{1,2\},g}(t_1,t_2,\x)
&=f_{\{1\}}(t_1,\x).
\end{aligned}
\end{equation}
Consequently,
\begin{equation}
\begin{aligned}
\phi_{\{1\},g}(t_1,\x)
&=
f_{\{1\}}(t_1,\x)-m_{\emptyset}(\x),\\
\phi_{\{2\},g}(t_2,\x)
&=
m_{\{2\}}(t_2,\x)-m_{\emptyset}(\x),\\
\phi_{\{1,2\},g}(t_1,t_2,\x)
&=
m_{\emptyset}(\x)-m_{\{2\}}(t_2,\x).
\end{aligned}
\end{equation}
If $T_1$ and $T_2$ are dependent conditional on $\X$, then
$m_{\{2\}}(t_2,\x)$ may vary with $t_2$. Thus, a structural term
involving only $t_1$ can induce nonzero components indexed by
$\{2\}$ and $\{1,2\}$.

\begin{proposition}[Sufficient conditions for exact correspondence]
\label{prop:dgp-block-correspondence}
Suppose that the treatments are conditionally independent given
$\X$, so that $g(\t\mid\x)
=
\prod_{j=1}^k g_j(t_j\mid\x).$
Suppose further that the outcome surface admits the representation
\begin{equation}
\Phi(\t,\x)
=
\sum_{A\in\mathcal F_0}
f_A(\t_A,\x),
\label{eq:structural-dgp-decomposition}
\end{equation}
where $\mathcal F_0\subseteq2^{[k]}$ is downward closed and
$f_{\emptyset}$ depends only on $\x$. Then each structural term $f_A$ contributes only to natural-law
M\"obius components indexed by subsets of $A$. Consequently,
\begin{equation}
\phi_{B,g}\equiv0
\qquad
\text{for every }B\notin\mathcal F_0.
\label{eq:support-correspondence}
\end{equation}

If, in addition, every nonempty structural term satisfies the
coordinatewise centering conditions
\begin{equation}
\int
f_A(\t_A,\x)
g_j(t_j\mid\x)\,dt_j
=
0,
\qquad
j\in A,
\label{eq:coordinatewise-centering}
\end{equation}
for every fixed $(\t_{A\setminus\{j\}},\x)$, then the structural
terms and the natural-law M\"obius components coincide:
\begin{equation}
\phi_{A,g}(\t_A,\x)
=
f_A(\t_A,\x),
\qquad
A\subseteq[k].
\label{eq:exact-unsmoothed-correspondence}
\end{equation}
\end{proposition}

\begin{proof}
Because both projection and M\"obius inversion are linear, it suffices
to consider the contribution of a single structural term
$f_A(\t_A,\x)$.

For each $S\subseteq[k]$, define its contribution to the projected
surface as
\begin{equation}
\eta^{(A)}_{S,g}(\t_S,\x)
:=
\mathbb E[
f_A(\T_A,\x)
\mid
\T_S=\t_S,\X=\x
].
\end{equation}
Under the product assignment law,
\begin{equation}
\eta^{(A)}_{S,g}(\t_S,\x)
=
\mathbb E[
f_A(\T_A,\x)
\mid
\T_{A\cap S}=\t_{A\cap S},\X=\x
],
\label{eq:projection-intersection}
\end{equation}
so this quantity depends on $S$ only through $A\cap S$.

The contribution of $f_A$ to the component indexed by $B$ is
\begin{equation}
\phi^{(A)}_{B,g}
=
\sum_{C\subseteq B}
(-1)^{|B|-|C|}
\eta^{(A)}_{C,g}.
\label{eq:termwise-mobius}
\end{equation}
Suppose $B\nsubseteq A$ and select $j\in B\setminus A$.
For every $C\subseteq B\setminus\{j\}$,
\begin{equation}
A\cap C
=
A\cap(C\cup\{j\}),
\end{equation}
and hence, by \eqref{eq:projection-intersection},
\begin{equation}
\eta^{(A)}_{C,g}
=
\eta^{(A)}_{C\cup\{j\},g}.
\end{equation}
The corresponding two terms in \eqref{eq:termwise-mobius} have
opposite signs and therefore cancel. It follows that
\begin{equation}
\phi^{(A)}_{B,g}=0
\qquad
\text{whenever }B\nsubseteq A.
\end{equation}
Thus, $f_A$ contributes only to components indexed by subsets of
$A$. Since $\mathcal F_0$ is downward closed, summing over
$A\in\mathcal F_0$ gives \eqref{eq:support-correspondence}.

Now suppose that \eqref{eq:coordinatewise-centering} holds.
If $A\nsubseteq S$, then at least one coordinate $j\in A\setminus S$
is averaged out in $\eta^{(A)}_{S,g}$. Conditional independence and
\eqref{eq:coordinatewise-centering} imply
\begin{equation}
\eta^{(A)}_{S,g}(\t_S,\x)=0.
\end{equation}
If $A\subseteq S$, all arguments of $f_A$ are conditioned on, and
therefore
\begin{equation}
\eta^{(A)}_{S,g}(\t_S,\x)
=
f_A(\t_A,\x).
\end{equation}
Hence
\begin{equation}
\eta^{(A)}_{S,g}(\t_S,\x)
=
\mathbb I\{A\subseteq S\}.
f_A(\t_A,\x).
\end{equation}
Substituting this expression into the M\"obius inversion gives
\begin{equation}
\phi^{(A)}_{B,g}
=
\begin{cases}
f_A, & B=A,\\
0, & B\neq A.
\end{cases}
\end{equation}
Summing over the structural terms in
\eqref{eq:structural-dgp-decomposition} proves
\eqref{eq:exact-unsmoothed-correspondence}.
\end{proof}

\paragraph{A DGP with exact main- and pairwise-component correspondence.}
Under the conditional product assignment law, let
$b_j(t_j,\x)$ be arbitrary univariate basis functions and define
their centered versions by
\begin{equation}
z_j(t_j,\x)
:=
b_j(t_j,\x)
-
\int
b_j(u_j,\x)
g_j(u_j\mid\x)\,du_j.
\end{equation}
Consider the outcome surface
\begin{equation}
\Phi(\t,\x)
=
\beta_{\emptyset}(\x)
+
\sum_{j=1}^k
\beta_j(\x)z_j(t_j,\x)
+
\sum_{\{j,\ell\}\in E}
\beta_{j\ell}(\x)
z_j(t_j,\x)z_\ell(t_\ell,\x),
\label{eq:centered-pairwise-dgp}
\end{equation}
where $E$ is a collection of unordered treatment pairs.

Because
\begin{equation}
\int
z_j(t_j,\x)g_j(t_j\mid\x)\,dt_j
=
0,
\end{equation}
all nonempty terms in \eqref{eq:centered-pairwise-dgp} satisfy the
coordinatewise centering conditions. Hence,
\begin{equation}
\begin{aligned}
\phi_{\emptyset,g}(\x)
&=
\beta_{\emptyset}(\x),\\
\phi_{\{j\},g}(t_j,\x)
&=
\beta_j(\x)z_j(t_j,\x),\\
\phi_{\{j,\ell\},g}(t_j,t_\ell,\x)
&=
\beta_{j\ell}(\x)
z_j(t_j,\x)z_\ell(t_\ell,\x),
\qquad
\{j,\ell\}\in E,
\end{aligned}
\end{equation}
and all remaining components are zero. 
% Under the kernel conditions of Corollary~\ref{cor:smoothed-dgp-block-correspondence}, the same one-to-one correspondence holds for the smoothed terms.

Therefore:
\begin{itemize}
    \item $E=\emptyset$ yields exact support correspondence with
    $\mathcal F_{\mathrm{main}}$;
    \item
    $E=\{\{j,j+1\}:1\le j\le k-1\}$ yields exact support
    correspondence with $\mathcal F_{\mathrm{adj}}$;
    \item
    $E=\{\{i,j\}:1\le i<j\le k\}$ yields exact support
    correspondence with $\mathcal F_{\mathrm{pair}}$.
\end{itemize}

\paragraph{Remark}
Importantly, the conditions above are sufficient but not necessary. Under a
dependent treatment assignment law, exact correspondence can still be enforced by defining the DGP terms directly as the reference-law-specific M\"obius components. Such terms, however, then depend on the assignment law and no longer represent a distribution-independent structural decomposition.

For the parity-constrained experimental design, conditional on the sign variables, the magnitudes $R_j$ remain mutually independent and $\E[h(T_j)\mid S_j,\x]=0$. Hence any structural term vanishes whenever at least one of its treatment coordinates is marginalized out, which prevents leakage in the unsmoothed natural-law projections.

\paragraph{Practical Selection of Block Family}
In real-world application, the active block family is generally unknown.
The first way to select the block family is use the domain knowledege. For the example of Introduction, we would like to select $\mathcal{F}_{\mathrm{adj}}$.
The second way is by cross-fitting validataion.
Specifically, we specify a relative small, nested collection of candidate families (using domain knowledge), such as $\mathcal F_{\mathrm{main}} \subseteq \mathcal F_{\mathrm{adj}} \subseteq \mathcal F_{\mathrm{pair}}$.
Then, for each candidate family, we train the estimator on the training folds and evaluated on a held-out fold using the factural prediction loss $\frac{1}{n_\mathrm{val}} \sum_i (y_i - \widehat \Phi_h^{\mathcal{F}} (\t_i,\x_i) )^2$.
We could start from $\mathcal F_{\mathrm{main}} $ and enlargd the family only when the reduction in validation loss exceeds its estiamated sampling uncertainty.
We can also include a complexity penalty to discourage unnecessary high-order components.
Since the factual prediction loss evaluates the performance only under the observed treatemtn distribution, it cannot directly validate reconstruction in regions with zero joint support.
We therefore treat this procedure as a practical and heuristic selection.

\section{AI Usage Statement}
During the preparation of this work, we used ChatGPT solely for language polishing to improve clarity, fluency, and grammatical accuracy.
The authors carefully reviewed and revised all AI-assisted content and take full responsibility for the final manuscript.

%% The file named.bst is a bibliography style file for BibTeX 0.99c
% \bibliographystyle{aaai2027}

\end{document}